\documentclass[10pt,twocolumn,letterpaper]{article}

\usepackage{booktabs,tabularx,array,placeins}

\usepackage[pagenumbers]{cvpr} %

\usepackage{pgfplots}
\usepgfplotslibrary{groupplots}
\pgfplotsset{compat=1.18}

\graphicspath{{figures/assets/}}

\usepackage[protrusion=true,expansion=true]{microtype}

\definecolor{cvprblue}{rgb}{0.21,0.49,0.74}
\usepackage[pagebackref,breaklinks,colorlinks,allcolors=cvprblue]{hyperref}

\def\confName{CVPR}
\def\confYear{2027}

\title{Pixel2Primitives: Geometry-Aware Reconstruction of Editable Scientific Figures}

\author{%
    Jinhui Yin\textsuperscript{1,7,*}\quad
    Daozhu Dong\textsuperscript{1,7,*}\quad
    Yiqun Kou\textsuperscript{2,7,*}\quad
    Kehan HU\textsuperscript{3,7}\quad
    Baoxiang Du\textsuperscript{4,7}\\
    Xu He\textsuperscript{1}\quad
    Danni Yang\textsuperscript{5,7}\quad
    Erfei Cui\textsuperscript{3,7}\quad
    Guanzhou Chen\textsuperscript{3,7}\quad
    Yuanqi Li\textsuperscript{1}\\
    Yanwen Guo\textsuperscript{1}\quad
    Zhihang Zhong\quad
    Lei Yang\textsuperscript{6}\quad
    Hongjie Zhang\textsuperscript{7,\ensuremath{\dagger}}\quad
    Qi Zhang\textsuperscript{5,7,\ensuremath{\dagger}}\\[5pt]
    {\small
        \textsuperscript{1}Nanjing University\quad
        \textsuperscript{2}Xi'an Jiaotong University\quad
        \textsuperscript{3}Shanghai Jiao Tong University}\\
    {\small
        \textsuperscript{4}Xiamen University\quad
        \textsuperscript{5}Fudan University\quad
        \textsuperscript{6}SenseTime\quad
        \textsuperscript{7}Shanghai Artificial Intelligence Laboratory}\\[4pt]
    {\small
        \textsuperscript{*}Equal contribution.\quad
        \textsuperscript{\ensuremath{\dagger}}Corresponding authors.}
}

\input{appendix/references}

\begin{document}
\twocolumn[{
    \renewcommand{\twocolumn}[1][]{#1}
    \maketitle
    \vspace{-10pt}
    
\begin{minipage}{\textwidth}
    \centering
    \includegraphics[width=\linewidth]{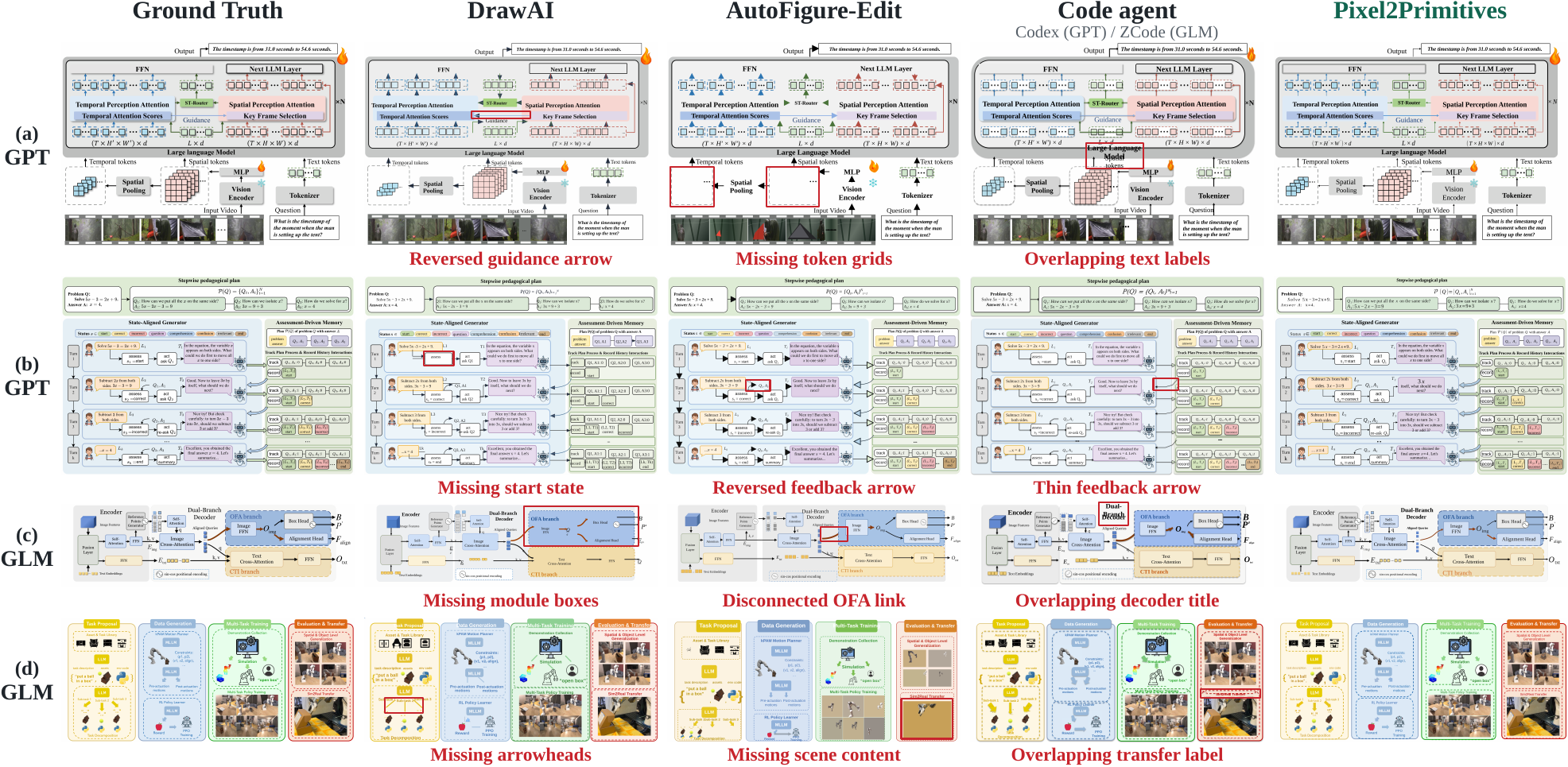}
    \captionof{figure}{Qualitative comparison on P2PBench using GPT-5.6 Sol (a, b) and GLM-5.3 Flash (c, d).
    Code agents are Codex (GPT) and ZCode (GLM). Red boxes mark baseline errors.}
    \label{fig:qualitative}
\end{minipage}

    \vspace{4pt}
}]

\begin{abstract}
Rasterized scientific figures preserve visual appearance but lack the object structure needed for editing, and existing image-to-code methods struggle to reconcile high visual fidelity with element-level editability. We present Pixel2Primitives, a geometry-aware agentic framework that reconstructs raster scientific figures as PowerPoint slides composed of native, editable elements. A domain-adapted SAM proposes element regions, which a VLM organizes into reconstruction tasks. To decouple visual perception from geometric construction, shapes and connectors are represented as hierarchies of parts, paths, and sample points. A VLM-based critic inspects the predicted geometry overlaid on image crops to correct geometric and structural errors, and numerical fitting then converts the refined observations into parameterized primitives and curves. We also build a scalable data engine that groups fragmented drawing paths in vector PDFs into coherent elements, yielding 98,861 figures with element-level annotations and editable PowerPoint reconstructions. We further introduce P2PBench, a benchmark of 150 scientific figures with expert-verified PowerPoint ground truth, to evaluate visual fidelity and element-level editability across text, shapes, and connections. Extensive experiments show that Pixel2Primitives substantially outperforms existing methods on both criteria.
\end{abstract}

\section{Introduction}
\label{sec:intro}

Scientific figures convey complex ideas, methods, and findings in compact visual form \citep{midway2020principles, jambor2021creating}. They are often encountered as raster images, a format also produced by modern image-generation models \citep{zala2024diagrammergpt,zhang2025scimage,zhu2026paperbanana}. Raster images preserve a figure's appearance but lack the underlying object structure needed for editing, so modifying labels or rearranging components can require laborious manual reconstruction \citep{sun2026scidiagramedit, shao2026livefigure}. This motivates methods that reconstruct raster scientific figures as native PowerPoint objects, which preserve visual fidelity and can be edited individually in widely used office software.

Existing raster-to-editable methods follow two broad paradigms. Traditional vectorization recovers appearance through contour tracing or primitive optimization, but does not necessarily produce coherent editing units \citep{selinger2003potrace,li2020diffvg,ma2022live}. Learning-based approaches either synthesize SVG code directly \citep{rodriguez2025starvector,yang2025omnisvg,wang2026internsvg} or use agentic workflows that combine perception tools with iterative visual feedback to produce editable SVG or PowerPoint artifacts \citep{lin2026autofigureedit,zhao2026crafter,cao2026drawai}. For dense scientific figures, two challenges remain (\cref{fig:qualitative}): recovering coherent objects from incomplete or fragmented region proposals, and accurately reconstructing their geometry and connectivity \citep{zhao2026crafter,cao2026drawai}. This calls for grounding object identities and geometric predictions in explicit image evidence.

To this end, we present \textbf{Pixel2Primitives}, a geometry-aware agentic framework that reconstructs raster scientific figures as native PowerPoint objects. A domain-adapted SAM 3~\citep{carion2026sam3} provides region proposals, which a VLM organizes into reconstruction tasks using full-image context. To decouple visual perception from geometric construction, we represent shapes and connectors as hierarchies of parts, paths, and sample points. This explicit representation lets a VLM-based critic inspect and refine geometry overlaid on image crops before numerical fitting constructs parameterized primitives and curves. We then restore visual styles from the source figure.

Adapting SAM to dense scientific figures requires instance-level annotations that are labor-intensive to obtain manually \citep{kembhavi2016diagram}. Unlike prior pipelines that derive training data from editable slides \citep{tang2025slidecoder} or presentation PDFs \citep{hazimeh2026slider}, we develop a scalable data engine for vector PDFs of research papers, where a single graphical element, such as a multi-segment arrow, can span multiple separately drawn paths. By grouping these fragments into coherent elements, the engine yields 98,861 figures with editable PowerPoint reconstructions and over 9.1M annotated instances that provide supervision for SAM adaptation.

Visual similarity alone cannot establish element-level editability \citep{ofengenden2025pptarena,fan2026refigbench,cao2026drawai}. We therefore introduce \textbf{P2PBench}, comprising 150 scientific figures curated from our corpus and held out from SAM adaptation. Each figure is paired with expert-verified PowerPoint ground truth and semantic annotations. P2PBench evaluates visual fidelity and element-level editability across text, shapes, and connections, assessing editability through editing-granularity checks and category-specific editing operations.

\noindent Our contributions are threefold:
\begin{itemize}
    \item We present \textbf{Pixel2Primitives}, a geometry-aware agentic framework that reconstructs raster scientific figures as native, editable PowerPoint objects by decoupling visual perception from geometric construction.

    \item We develop a scalable PDF-to-PPTX data engine that recovers coherent elements from fragmented drawing paths, and use it to construct a dataset of 98,861 scientific figures with over 9.1M annotated element instances. Each figure pairs a raster image with an editable PowerPoint reconstruction.

    \item We introduce \textbf{P2PBench}, an expert-verified benchmark of 150 scientific figures for evaluating visual fidelity and element-level editability.
\end{itemize}

\section{Related Work}

\noindent\textbf{Raster-to-Editable Reconstruction.}
Raster-to-editable reconstruction spans geometric vectorization and graphics program synthesis. Classical methods trace contours or stroke centerlines \citep{selinger2003potrace,hilaire2006robust}. Differentiable rasterization optimizes paths \citep{li2020diffvg,ma2022live,xing2024svgdreamer,wu2025chat2svg}, while raster-supervised learning recovers vector representations \citep{reddy2021im2vec}. However, low-level paths do not necessarily form coherent objects for editing. Graphics program synthesis captures higher-level structure through compositional sketch programs \citep{ellis2018learning} and image-conditioned SVG or TikZ generation \citep{belouadi2024detikzify,rodriguez2025starvector,yang2025omnisvg,wang2026internsvg}.

Recent pipelines reconstruct editable slides from images \citep{hazimeh2026slider,tang2025slidecoder}, convert scientific figures to SVG through segmentation-assisted template refinement \citep{lin2026autofigureedit}, or generate PowerPoint figures from text \citep{shao2026livefigure}. Rendering feedback guides SVG generator training \citep{rodriguez2025rlrf} and agentic refinement \citep{wei2025diagramagent,zheng2025pptagent,zhu2026autofigure,sun2025vispainter,zhao2026crafter,cao2026drawai,liu2026figtree}, while VectorHarness verifies recovered objects and relationships \citep{tang2026vectorharness}. Yet layout fidelity does not ensure accurate geometry in dense scientific figures \citep{zhao2026crafter,wang2026pptbench}. Inspired by multimodal reasoning with sketches and visual annotations \citep{hu2024visualsketchpad,collins-etal-2026-sketchvlm}, Pixel2Primitives decouples visual perception from geometric construction. It represents shapes and connectors as parts, paths, and sample points, which are overlaid on local crops for critic-guided refinement. Numerical fitting then converts the refined observations into native PowerPoint objects.

\noindent\textbf{Visual Grounding and Document Reverse Engineering.}
Visual grounding and segmentation provide spatial priors, from box and point localization \citep{liu2024grounding,wang2026locateanything} to pixel-level masks \citep{kirillov2023segment,ravi2025sam2,carion2026sam3}. SlideCoder combines recursive segmentation with layout-aware code assembly \citep{tang2025slidecoder}, while SliDer uses detected boxes as SVG priors \citep{hazimeh2026slider}. Existing pipelines derive supervision from editable PowerPoint files converted to executable code \citep{tang2025slidecoder}, raster-SVG pairs from presentation PDFs \citep{hazimeh2026slider}, or PPTX annotations for segmentation adaptation \citep{zheng-etal-2026-slideforge}. However, a logical element in a research paper PDF may comprise multiple drawing paths. Pixel2Primitives therefore introduces a PDF-to-PPTX engine that parses drawing paths and groups fragmented primitives into annotated element instances, yielding 98,861 figures and 9.1M instances for SAM adaptation.

\noindent\textbf{Evaluating Editable Reconstructions.}
Editable reconstruction benchmarks assess visual fidelity, structural consistency, and editing behavior. ReFigBench and PPTBench combine visual assessment with artifact and diagram checks \citep{fan2026refigbench,wang2026pptbench}; DrawAI-Bench uses element annotations, deterministic metrics, and VLM rubrics \citep{cao2026drawai}; VectorHarness-Bench tests executable object edits and relationship preservation \citep{tang2026vectorharness}. Building on these efforts, P2PBench focuses on scientific figures, with 150 figures from 10 conferences across three difficulty levels. Each figure is paired with expert-verified PowerPoint ground truth and element-level and semantic annotations. It evaluates \emph{Fidelity} at annotated locations and \emph{Editability} through editing-granularity checks and category-specific operations on text, shapes, and connections.

\section{Pixel2Primitives Framework}

\begin{figure*}[t]
    \centering
    \includegraphics[width=\linewidth]{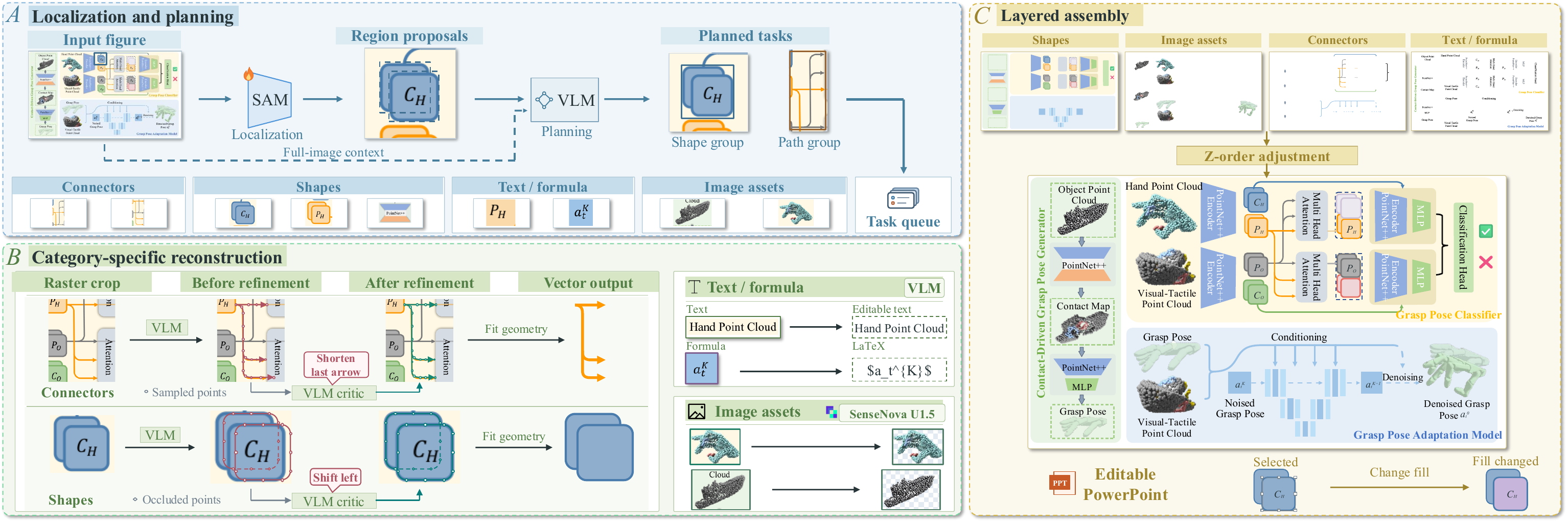}
    \caption{Overview of Pixel2Primitives.
    (A)~A VLM combines SAM proposals with full-image context to plan reconstruction tasks for shapes, connectors, text, and image assets.
    (B)~Shapes and connectors are reconstructed through point sampling, VLM critic feedback, and geometric fitting. Text and formulas become editable text and equations; image assets are restored as transparent layers.
    (C)~Reconstructed elements are mapped to the source coordinates and assembled with Z-order adjustment into an editable PowerPoint slide.}
    \label{fig:overview}
\end{figure*}

\paragraph{Problem formulation.}
Given a raster scientific figure $I\in\mathbb{R}^{H\times W\times 3}$, our goal is to reconstruct a PowerPoint slide that preserves its visual appearance and supports element-level editing:
\begin{equation}
  \widehat{D}=\{e_k\}_{k=1}^{K},\quad e_k=(c_k,\,g_k,\,s_k,\,z_k),
  \label{eq:slide}
\end{equation}
where each element $e_k$ has a content category $c_k$, geometry or content $g_k$, style attributes $s_k$, and stacking order $z_k$. We consider four categories, $c_k\in\{\textsc{shape},\textsc{conn},\textsc{text},\textsc{img}\}$: shapes, connectors (including standalone lines), text (including formulas), and image assets. As shown in \cref{fig:overview}, Pixel2Primitives (A)~plans category-specific reconstruction tasks (\cref{sec:planning}), (B)~reconstructs each task in a dedicated branch (\cref{sec:geometry,sec:assets_text}), and (C)~assembles the results into $\widehat{D}$ by Z-order (\cref{sec:assembly}).

\subsection{Localization and Planning}
\label{sec:planning}

Adapted to dense thin lines and overlapping elements with instance annotations from our data engine (\cref{sec:data_pipeline}), SAM~\cite{carion2026sam3} yields region proposals $\mathcal{P}$ with precise boundaries for shapes and connectors. However, a proposal often covers only a fragment of an element (dashed boxes in \cref{fig:overview}A) and lacks the semantics needed for grouping. Conversely, a VLM understands elements and their relations across the full figure but predicts coordinates less reliably. We therefore let the VLM plan reconstruction tasks over SAM proposals with full-image context. After merging highly overlapping proposals and clustering the rest by spatial overlap into groups $\{\mathcal{P}_m\}$, a VLM planner produces the task set
\begin{equation}
  \mathcal{Q}=\textstyle\bigcup_m \Phi_{\text{plan}}(I,\mathcal{P}_m),\quad q_i=(b_i,\,c_i,\,d_i)\in\mathcal{Q},
  \label{eq:plan}
\end{equation}
where each task $q_i$ specifies a refined box $b_i$, a category $c_i$, and a description $d_i$ of the elements to recover. In doing so, the planner merges fragments, discards spurious proposals, and groups elements that must be reconstructed jointly: overlapping shapes whose occluded contours must be resolved together form a \emph{shape group}, and connectors sharing trunks or junctions form a \emph{path group} (\cref{fig:overview}A). Treating each group as one task keeps shared structure consistent while retaining the identity of every shape and path for editing.

Text, formulas, and image assets are not covered by SAM proposals and are localized by the VLM. Since their recovery hinges on box accuracy (\eg, font size follows text height), we fuse global and local localization: coarse boxes predicted on the full figure ensure complete coverage, and re-localizing each element within an enlarged crop around its coarse box yields tight boundaries at higher effective resolution. All tasks then enter a task queue and are dispatched to category-specific branches.

\subsection{Shape and Connector Reconstruction}
\label{sec:geometry}

Rather than letting the VLM generate drawing code directly, we decouple visual perception from geometric construction. For each task $q_i$, the VLM predicts geometric observations in the local coordinates of the crop $I_{b_i}$:
\begin{equation}
  Z_i=\{(\mathbf{P}_l,\,\tau_l,\,\mathbf{o}_l)\}_{l=1}^{L_i},
  \label{eq:obs}
\end{equation}
where each path $l$ is an ordered sequence of sample points $\mathbf{P}_l$ annotated with a primitive type $\tau_l$ and per-point occlusion flags $\mathbf{o}_l$. Paths are organized into parts and share point references at junctions, covering both shape contours and connector trajectories with straight and curved segments. Within a shape group, occlusion flags mark contour points hidden behind other shapes (\cref{fig:overview}B), so that each shape retains its complete contour rather than being truncated at visible boundaries.

\paragraph{Critic-guided refinement.}
We render $Z_i$ as a visual prompt $\mathcal{V}(I_{b_i},Z_i)$ by linking indexed points into line and curve segments according to $\tau_l$ and overlaying them on the crop. A VLM critic inspects the overlay and issues targeted feedback on specific points, paths, or parts (\eg, ``shorten last arrow'' and ``shift left'' in \cref{fig:overview}B), which revises both coordinates and structure:
\begin{equation}
  Z_i^{(t+1)}=\Phi_{\text{rev}}\big(Z_i^{(t)},\,\Phi_{\text{critic}}(\mathcal{V}(I_{b_i},Z_i^{(t)}))\big).
  \label{eq:critic}
\end{equation}
The loop repeats until the critic accepts the result or the budget of $T$ rounds is exhausted, yielding $Z_i^\star$.

\paragraph{Geometric fitting.}
A geometric constructor $\mathcal{F}$ converts the refined observations into editable geometry $G_i=\mathcal{F}(Z_i^\star)$ by fitting parameterized primitives~\cite{virtanen2020scipy}, or by constructing freeform paths~\cite{fritsch1984monotone} where no primitive applies. Since the observation schema mirrors the primitive interfaces of PowerPoint and the scene representation of our data engine, $G_i$ maps directly to native preset shapes, connectors, and freeforms. The VLM then estimates visual styles, including fill and stroke colors, stroke widths, dash patterns, and arrowheads, and the styled geometry is mapped back to $I$ through the inverse crop transformation. Finally, we compare all reconstructed path groups with $I$ to recover missed thin connectors as new tasks and consolidate duplicated or disconnected paths (see Appendix~\ref*{app:method_details}).

\subsection{Text and Image Asset Recovery}
\label{sec:assets_text}

Within each text box, the VLM recognizes the content and distinguishes plain text from formulas (\cref{fig:overview}B, right). Font size is derived from the height of the tight box obtained in \cref{sec:planning}, and the remaining attributes (\eg, weight, color, and alignment) are inferred from the local region. Plain text becomes editable text boxes, whereas formulas are transcribed into \LaTeX{}, converted via MathML into OMML, and embedded as native Office equations. For each image asset, we crop its refined box from $I$, remove overlapping foreground such as labels or connectors with an image editing model~\cite{diao2026sensenova15}, and apply background removal to obtain a transparent layer at the original position and extent.

\subsection{Layered Assembly}
\label{sec:assembly}

All recovered elements are placed as category layers in the coordinate frame of $I$ (\cref{fig:overview}C). Following the typical drawing order of scientific figures, we initialize the stacking order $z_k$ in \cref{eq:slide} by category, $\textsc{shape}\prec\textsc{img}\prec\textsc{conn}\prec\textsc{text}$, and a Z-order adjustment then resolves exceptions among overlapping objects using geometric containment, visibility cues, and VLM occlusion judgments. Finally, \texttt{python-pptx}~\cite{pythonpptx} with extended OOXML interfaces assembles all elements into $\widehat{D}$, retaining object, part, and path identities so that each element remains editable at its intended granularity (\eg, changing the fill of a single shape in \cref{fig:overview}C).

\section{Scalable Data Engine}
\label{sec:data_pipeline}

\begin{figure*}[t]
    \centering
    \includegraphics[width=\linewidth]{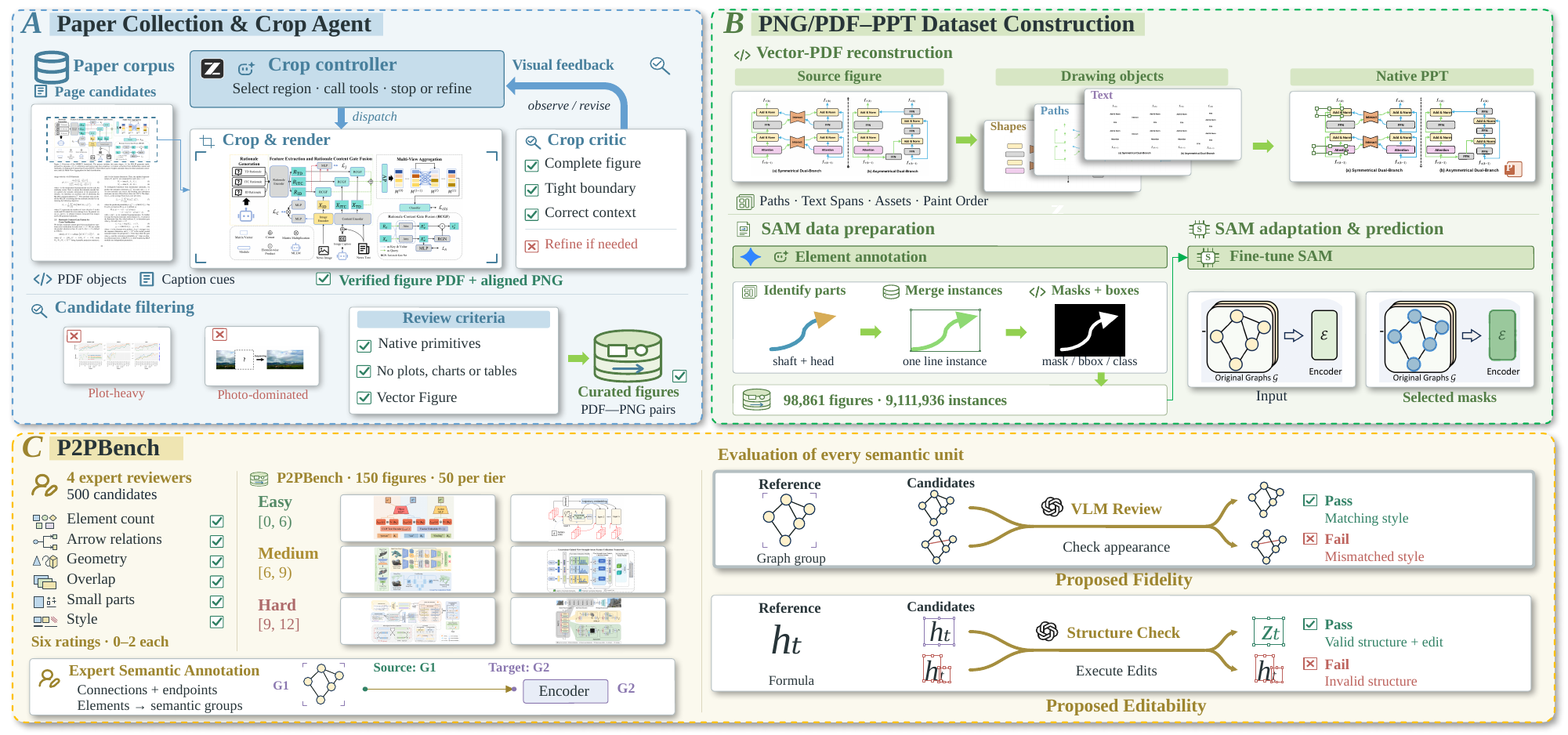}
    \caption{Overview of our data engine and benchmark.
    (A)~Framework figures are cropped from papers under critic verification and filtered for native-primitive content.
    (B)~Vector PDFs are reconstructed into native PowerPoint objects and grouped into element instances to fine-tune SAM.
    (C)~P2PBench contains 150 expert-rated figures across three difficulty levels and evaluates Fidelity and Editability on semantic units.}
    \label{fig:data_overview}
\end{figure*}

Localizing and classifying elements in raster scientific figures requires supervision at the level of complete graphical elements. Vector PDFs of published papers retain geometry and drawing attributes that can provide this supervision. Our data engine automatically extracts and annotates these figures in a shared scene that supports native PPTX rendering and SVG export. We use the resulting instance annotations to adapt SAM for scientific figure reconstruction.

\subsection{Figure Extraction and Reconstruction}
\label{sec:paper_collection}
\label{sec:pdf_reconstruction}

As shown in \cref{fig:data_overview}A, we extract candidate framework figures from papers collected across major conferences. GLM-5.3 Flash~\cite{zaiGlm53Flash} locates and crops the candidates, while a crop critic checks completeness, boundary tightness, and context to guide refinement. Qwen3.8-Max~\cite{alibaba2026qwen38max} then selects figures depicting architectures, pipelines, or component relationships suitable for native PPT primitives. Retaining the selected regions as PDFs preserves the vector content needed for reconstruction.

The upper part of \cref{fig:data_overview}B illustrates how these PDFs are converted into editable scenes. We use PyMuPDF~\cite{pymupdf} to parse their drawing objects into a structured representation that retains source identifiers, geometry, styles, and paint order. This representation keeps each reconstructed object linked to its source. We construct PowerPoint objects with \texttt{python-pptx}~\cite{pythonpptx} and DrawingML, mapping source coordinates to the slide canvas and using paint order to preserve layering.

We choose each object's PowerPoint representation according to its source content. Text becomes editable text boxes with content and layout attributes from the PDF. Geometrically validated contours become native preset shapes, while complex or unmatched contours remain editable freeforms. Formulas stored as vector paths follow the same process, and embedded images remain independent picture objects. Rendered PPTX outputs closely match the source PDF figures, as reported in Table~S3 of Appendix~\ref*{app:sam_training}. This fidelity provides a consistent visual basis for subsequent instance annotation. The result is an editable decomposition, but a single graphical element may still span several objects.

\subsection{Element Classification and Grouping}
\label{sec:semantic_enrichment}

To obtain element annotations from this decomposition, we first classify objects using geometry and native object types. Gemini 3.8 Flash~\cite{deepmind2026gemini38flash} resolves ambiguous cases using numbered views of each target and its local context.

The arrow example in \cref{fig:data_overview}B illustrates the grouping step: its shaft and head form one annotation instance. Deterministic rules handle such cases, including the three faces of a cuboid. Additional grouping candidates are generated from geometric relationships and verified by the VLM using isolated renderings and their original context. Validated groups become annotation targets, with ownership checks preventing conflicting assignments while preserving constituent records and source identifiers. Appendix~\ref*{app:element_annotation} details the annotation hierarchy and training labels.

\subsection{Training Supervision}
\label{sec:domain_supervision}

These annotations let us supervise localization at the granularity of complete lines and shapes. For each instance, we render its constituent PDF drawing objects together at the original figure resolution. The resulting masks retain element contours and gaps between dashed strokes. We derive bounding boxes and areas from these masks and export COCO~\cite{lin2014coco} annotations with class labels, source identifiers, and grouping metadata.

These targets provide the supervision for SAM adaptation shown in \cref{fig:data_overview}B. Training focuses on lines and shapes; text and image annotations remain in the scene but are excluded from SAM adaptation. Appendix~\ref*{app:sam_training} reports the dataset statistics and training settings.

\section{P2PBench}
\label{sec:benchmark}

We introduce \textbf{P2PBench}, a benchmark of 150 scientific framework figures drawn from the held-out test split of our dataset (Appendix~\ref*{app:sam_training}). Given a raster figure, the task is to reconstruct its appearance and constituent elements as editable PPT objects. Each example pairs a PowerPoint reference verified by experts with semantic annotations, supporting evaluation of both reconstruction fidelity and editability.

\subsection{Construction and Annotation}
\label{sec:benchmark_construction}

To construct the benchmark shown in \cref{fig:data_overview}C, we randomly sample 500 candidate figures from the 10 conferences. Four experts assess them along six dimensions: element count, connection complexity, geometric complexity, layering and occlusion, number of small elements, and style complexity. Based on their aggregated ratings, we divide the figures into three difficulty levels (easy, medium, and hard) and select 50 figures from each.

For each selected figure, experts verify the PowerPoint reference generated by the data engine, convert formulas encoded as vector paths into native Office equations (OMML), and annotate semantic groups and connections. Semantic groups identify complete graphical structures while preserving editable constituents. For example, the circles and lines depicting a neural network form one group. Connection annotations specify the linked units and directions. These annotations define the units used to evaluate fidelity and editability at both the element and semantic group levels.

\subsection{Evaluation Metrics}
\label{sec:benchmark_evaluation}
\label{sec:benchmark_annotations}

We evaluate reconstruction quality using common image metrics and two proposed metrics, \emph{Fidelity} and \emph{Editability}. Fidelity assesses semantic correctness, while Editability measures practical editability. Both operate on three categories of annotated units. The \emph{text} category includes plain text and formulas. The \emph{connections} category represents topological relationships between semantic units, as annotated by experts. The \emph{shapes} category covers all remaining graphical content, including images, and is evaluated at the granularity of semantic groups annotated by experts.

\noindent\textbf{Rendered-image Metrics.}\quad
We assess overall visual similarity using 1-MSE, SSIM~\cite{wang2004image}, and Edge F1~\cite{arbelaez2011contour}. All scores are reported on a 0--100 scale, with higher values indicating better similarity. For Edge F1, we use Canny~\cite{canny1986edge} edge maps with a one-pixel matching tolerance in Chebyshev distance.

\noindent\textbf{Fidelity.}\quad
Each semantic unit has a ground-truth (GT) bounding box and category-specific reference information: text content, connection relationships, or the inventory of constituent elements in a semantic shape group.

The Fidelity evaluation in \cref{fig:data_overview}C uses a VLM judge for each category to compare the reference and reconstructed figures. The judge uses full images and crops from the same GT bounding box. For text, it assesses content and appearance. For connections, it checks linked objects, directions, and connector geometry. For shape groups, it checks constituent completeness and visual appearance, including image assets. Shape evaluation also uses the GT constituent inventory and a highlighted view of group members. Each unit receives a binary score $f_i\in\{0,1\}$ indicating whether it passes these checks.

\noindent\textbf{Editability.}\quad
The Editability evaluation in \cref{fig:data_overview}C consists of structural validation and operation validation. A VLM first matches each GT unit to its corresponding objects in the reconstructed PPT. Structural validation then checks whether these objects preserve the reference editing structure and granularity. Text must retain the text box granularity of the reference. Arrow shafts and heads must form a single editing unit, and shape groups must preserve their constituent objects. Native shapes and image assets must retain their respective editable representations. Missing objects or raster replacements of originally editable graphical structures fail this check.

Structurally valid units undergo the independent editing operations listed in Appendix~\ref*{app:edit_operations}. Each operation receives 1 if successful and 0 otherwise. We average operation scores within each target and then average target scores within each unit. Text and connections each have one edit target, while semantic shape groups contain one target per constituent element, including native shapes and images.

Let $s_i\in\{0,1\}$ denote the result of structural validation, $M_i$ the number of edit targets, and $q_{ij}$ the fraction of applicable operations that succeed for target $j$. The editability score for unit $i$ is
\begin{equation}
    e_i =
    \begin{cases}
        0, & s_i=0, \\[2pt]
        \displaystyle \frac{1}{M_i}\sum_{j=1}^{M_i}q_{ij},
        & s_i=1.
    \end{cases}
\label{eq:unit_editability}
\end{equation}

\noindent\textbf{Aggregation.}\quad
Let $\mathcal{U}_{k,c}$ be the annotated units of category $c$ in case $k$, and $\mathcal{K}_d$ the cases at difficulty level $d$. We compute
\begin{equation}
\begin{aligned}
F_{c,d} &= \frac{1}{|\mathcal{K}_d|}\sum_{k\in\mathcal{K}_d}
\frac{\sum_{i\in\mathcal{U}_{k,c}}f_i}{|\mathcal{U}_{k,c}|},\\
E_{c,d} &= \frac{1}{|\mathcal{K}_d|}\sum_{k\in\mathcal{K}_d}
\frac{\sum_{i\in\mathcal{U}_{k,c}}e_i}{|\mathcal{U}_{k,c}|}.
\end{aligned}
\end{equation}

We then macro-average across difficulty levels for category scores, across categories for difficulty scores, and across both for Overall scores. Agreement with human expert judgments is reported in Appendix~G, where our automatic scores show positive correlations with expert ratings.

\section{Experiments}
\label{sec:experiments}

\begin{table*}[t]
    \centering
    \caption{Performance comparison on PPTBench~\cite{wang2026pptbench}. Gate denotes the gate-passing rate, and Passed denotes the mean score among gate-passing tasks. Score equals Layout + Text + Graphics before independent rounding; these means include zeros for gated tasks. Gray rows retain official PPTBench results and harness names, including OpenCode; our GLM harness on P2PBench is ZCode. Best results within each backbone group are in \textbf{bold}.}
    \label{tab:pptbench_results}
    \renewcommand{\arraystretch}{1.12}
    \setlength{\tabcolsep}{4pt}
    \small
    \begin{tabular*}{\textwidth}{@{}l@{\extracolsep{\fill}}llrrrrrr@{}}
        \toprule
        \textbf{Method / Harness} & \textbf{Backbone} & \textbf{Effort}
        & \multicolumn{1}{c}{\textbf{Score} $\uparrow$}
        & \multicolumn{1}{c}{\textbf{Gate} $\uparrow$}
        & \multicolumn{1}{c}{\textbf{Passed} $\uparrow$}
        & \multicolumn{1}{c}{\textbf{Layout} $\uparrow$}
        & \multicolumn{1}{c}{\textbf{Text} $\uparrow$}
        & \multicolumn{1}{c}{\textbf{Graphics} $\uparrow$} \\
        & & & \multicolumn{1}{c}{/100}
        & \multicolumn{1}{c}{(\%)}
        & \multicolumn{1}{c}{/100}
        & \multicolumn{1}{c}{/30}
        & \multicolumn{1}{c}{/40}
        & \multicolumn{1}{c}{/30} \\
        \midrule
        {\color{gray}Codex} & {\color{gray}GPT-5.6 Sol} & {\color{gray}High}
        & {\color{gray}28.28} & {\color{gray}31.8} & {\color{gray}88.9}
        & {\color{gray}9.28} & {\color{gray}10.27} & {\color{gray}8.73} \\

        {\color{gray}OpenCode} & {\color{gray}GLM-5.3 Flash} & {\color{gray}Max}
        & {\color{gray}32.42} & {\color{gray}36.8} & {\color{gray}88.1}
        & {\color{gray}10.45} & {\color{gray}12.61} & {\color{gray}9.36} \\

        {\color{gray}Claude Code} & {\color{gray}Claude Opus 5} & {\color{gray}High}
        & {\color{gray}33.12} & {\color{gray}40.8} & {\color{gray}81.2}
        & {\color{gray}10.62} & {\color{gray}14.06} & {\color{gray}8.43} \\

        {\color{gray}Claude Code} & {\color{gray}Qwen3.8-Max} & {\color{gray}XHigh}
        & {\color{gray}47.69} & {\color{gray}53.2} & {\color{gray}89.7}
        & {\color{gray}15.51} & {\color{gray}17.99} & {\color{gray}14.19} \\
        \midrule
        AutoFigure-Edit & GPT-5.6 Sol & High
        & 71.57 & 76.8 & 93.2 & 22.49 & 28.84 & 20.24 \\
        \textbf{Pixel2Primitives} & GPT-5.6 Sol & High
        & \textbf{79.64} & \textbf{84.8} & \textbf{93.9}
        & \textbf{24.51} & \textbf{32.18} & \textbf{22.95} \\
        \midrule
        AutoFigure-Edit & GLM-5.3 Flash & High
        & 34.78 & 48.8 & 71.3 & 9.47 & 16.15 & 9.16 \\
        \textbf{Pixel2Primitives} & GLM-5.3 Flash & High
        & \textbf{64.23} & \textbf{68.8} & \textbf{93.4}
        & \textbf{19.69} & \textbf{26.09} & \textbf{18.44} \\
        \bottomrule
    \end{tabular*}
\end{table*}

\begin{table*}[t]
    \centering
    \caption{Performance comparison on P2PBench. Best raster-input results within the GPT-5.6 Sol and GLM-5.3 Flash groups are in \textbf{bold}.}
    \label{tab:p2p_benchmark_results}
    \renewcommand{\arraystretch}{1.12}
    \setlength{\tabcolsep}{3.1pt}
    \small
    \begin{tabular}{@{}ll*{11}{r}@{}}
        \toprule
        \textbf{Method / Harness} & \textbf{Backbone}
        & \multicolumn{3}{c}{\textbf{Rendered image} $\uparrow$}
        & \multicolumn{4}{c}{\textbf{Fidelity} $\uparrow$}
        & \multicolumn{4}{c}{\textbf{Editability} $\uparrow$} \\
        \cmidrule(lr){3-5} \cmidrule(lr){6-9} \cmidrule(l){10-13}
        &
        & \textbf{1-MSE} & \textbf{SSIM} & \textbf{Edge F1}
        & \textbf{Text} & \textbf{Conn.} & \textbf{Shapes} & \textbf{Overall}
        & \textbf{Text} & \textbf{Conn.} & \textbf{Shapes} & \textbf{Overall} \\
        \midrule
        DrawAI & GPT-5.6 Sol & 95.74 & 72.65 & 68.72 & 80.90 & 65.47 & 80.95 & 75.77 & 74.55 & 5.59 & 86.48 & 55.54 \\
        AutoFigure-Edit & GPT-5.6 Sol & 95.92 & 74.23 & 72.10 & 93.11 & 84.87 & 82.81 & 86.93 & 90.72 & 84.09 & 79.46 & 84.76 \\
        CraftEditor & GPT-5.6 Sol & 95.27 & 70.09 & 64.00 & 85.68 & 66.32 & 74.27 & 75.43 & 83.19 & 85.75 & 74.86 & 81.27 \\
        Codex & GPT-5.6 Sol & 96.21 & 73.52 & 72.33 & 85.18 & 72.49 & 81.72 & 79.80 & 84.74 & 80.08 & 69.47 & 78.10 \\
        \textbf{Pixel2Primitives} & GPT-5.6 Sol & \textbf{97.34} & \textbf{83.11} & \textbf{84.00} & \textbf{94.70} & \textbf{93.62} & \textbf{94.76} & \textbf{94.36} & \textbf{94.09} & \textbf{94.01} & \textbf{92.10} & \textbf{93.40} \\
        \midrule
        DrawAI & GLM-5.3 Flash & 94.78 & 68.11 & 58.20 & 63.93 & 45.98 & 64.94 & 58.28 & 75.83 & 6.78 & 88.66 & 57.09 \\
        AutoFigure-Edit & GLM-5.3 Flash & 93.05 & 60.49 & 34.29 & 88.78 & 63.95 & 64.35 & 72.36 & 90.34 & 76.51 & 71.77 & 79.54 \\
        CraftEditor & GLM-5.3 Flash & 93.66 & 60.39 & 33.51 & 65.44 & 42.33 & 25.62 & 44.46 & 87.43 & 83.95 & 78.78 & 83.39 \\
        ZCode & GLM-5.3 Flash & 95.07 & 68.07 & 62.04 & 85.93 & 72.12 & 80.29 & 79.45 & \textbf{93.96} & 86.06 & 62.45 & 80.82 \\
        \textbf{Pixel2Primitives} & GLM-5.3 Flash & \textbf{96.96} & \textbf{80.50} & \textbf{82.10} & \textbf{94.06} & \textbf{91.25} & \textbf{92.34} & \textbf{92.55} & 93.20 & \textbf{93.61} & \textbf{89.98} & \textbf{92.26} \\
        \midrule
        Claude Code & Claude Opus 5 & 96.02 & 74.08 & 74.93 & 94.24 & 86.76 & 92.12 & 91.04 & 91.44 & 86.94 & 69.36 & 82.58 \\
        Claude Code & Qwen3.8-Max & 95.76 & 71.28 & 68.29 & 90.44 & 82.83 & 91.09 & 88.12 & 93.28 & 83.55 & 74.70 & 83.84 \\
        \bottomrule
    \end{tabular}
\end{table*}

\subsection{Experimental Setup}
\label{sec:experimental_setup}

\paragraph{Benchmarks and Protocol.}
We evaluate on two benchmarks: PPTBench~\cite{wang2026pptbench} and our P2PBench. For PPTBench, we evaluate all 500 tasks with the image gate disabled for AutoFigure-Edit and Pixel2Primitives. All other gates and scoring criteria follow the original protocol; details are provided in Appendix~\ref*{app:baseline_configuration}. For P2PBench, all systems are evaluated on the same 150 raster figures, with expert-verified reference PPTs and semantic annotations reserved exclusively for evaluation. P2PBench uses the metrics defined in \cref{sec:benchmark_evaluation}, with GPT-5.6 Luna~\cite{openai2026gpt56} (high reasoning effort) as the VLM judge. For methods producing SVG, we apply format-specific adaptations, detailed in Appendix~\ref*{app:svg_adaptation}.

\paragraph{Baselines and Backbones.}
On P2PBench, we compare Pixel2Primitives with three reconstruction baselines: DrawAI-Flow~\cite{cao2026drawai} (abbreviated as DrawAI), AutoFigure-Edit~\cite{lin2026autofigureedit}, and CraftEditor~\cite{zhao2026crafter}, as well as four harness--backbone configurations: Codex~\cite{openaiCodex} (GPT-5.6 Sol~\cite{openai2026gpt56}), ZCode~\cite{zaiZCode} (GLM-5.3 Flash~\cite{zaiGlm53Flash}), Claude Code~\cite{anthropicClaudeCode} (Opus 5~\cite{anthropic2026opus5}), and Claude Code (Qwen3.8-Max~\cite{alibaba2026qwen38max}). For reconstruction baselines, we replace only the backbone with GPT-5.6 Sol or GLM-5.3 Flash, preserving their original workflows and configurations. All our reconstruction and harness runs use high reasoning effort. On PPTBench, we evaluate Pixel2Primitives and AutoFigure-Edit, with official harness results included for reference. Additional implementation details are provided in Appendix~\ref*{app:baseline_configuration}.

\subsection{Main Results}
\label{sec:main_results}

\subsubsection{Results on PPTBench}

\paragraph{Overall Performance.}
Table~\ref{tab:pptbench_results} compares Pixel2Primitives with AutoFigure-Edit under the same modified protocol, with official PPTBench harness results included for reference. Pixel2Primitives achieves scores of 79.64 with GPT-5.6 Sol and 64.23 with GLM-5.3 Flash, outperforming AutoFigure-Edit by 8.07 and 29.45 points under the same backbones, respectively. Our method also consistently improves Layout, Text, and Graphics scores.

\paragraph{Backbone Robustness.}
AutoFigure-Edit relies on VLMs to generate lengthy SVG code, which may increase its dependence on backbone capabilities. Its overall score drops from 71.57 with GPT-5.6 Sol to 34.78 with GLM-5.3 Flash. In contrast, Pixel2Primitives exhibits a smaller decrease of 15.41 points (79.64 to 64.23), with gate-passing cases maintaining similarly high scores of 93.90 and 93.40 across the two backbones. These results suggest that Pixel2Primitives is more robust across different backbones.

\subsubsection{Results on P2PBench}

\paragraph{Overall Performance.}
Table~\ref{tab:p2p_benchmark_results} presents the results on P2PBench. Pixel2Primitives (GPT-5.6 Sol) achieves the best performance across all metrics, including Overall Fidelity (94.36) and Editability (93.40), surpassing the strongest baselines by 3.32 and 8.64 points, respectively. It also consistently outperforms AutoFigure-Edit under both GPT and GLM backbones, demonstrating its effectiveness in preserving visual fidelity and editability.

\paragraph{Limitations of Image-level Metrics.}
Image-level metrics do not fully reflect output quality. For example, CraftEditor (GLM) achieves 93.66 in 1-MSE but only 44.46 in Overall Fidelity, partly because large background regions can inflate pixel-wise similarity. Moreover, SSIM and Edge F1 are sensitive to minor spatial shifts, while none of these metrics captures semantic correctness or element-level editability.

\paragraph{Connection Fidelity and Editability.}
Connections encode the topology of scientific figures, yet their thin structures and small arrowheads make them difficult to reconstruct accurately. Pixel2Primitives achieves the highest connection Fidelity (93.62) and Editability (94.01), outperforming the strongest baselines by 6.86 and 7.07 points, respectively. However, high Fidelity does not imply high Editability: DrawAI (GPT) achieves 65.47 in connection Fidelity but only 5.59 in Editability, highlighting the importance of preserving native editing structures beyond visual appearance.

\subsection{Ablation Studies}
\label{sec:ablation_studies}

We ablate the key components of each pipeline stage on all 150 P2PBench figures, with GLM-5.3 Flash as the fixed backbone; each variant modifies a single component of the full model (Table~\ref{tab:ablation_results}). For localization and planning, we replace SAM proposals with direct VLM coordinate predictions, use the pretrained SAM without domain adaptation, and bypass VLM planning by treating SAM boxes directly as reconstruction tasks. For geometric reconstruction, \emph{Direct code construction} uses the VLM to generate code that directly creates shapes and connectors with the \texttt{python-pptx} library, replacing sample-point prediction and numerical fitting. The critic revises this code from rendered feedback. We also disable the VLM critic so that geometry is reconstructed from a single prediction.

\begin{table}[t]
    \centering
    \caption{Ablation study on P2PBench with GLM-5.3 Flash. Conn. denotes connections. Best results are in \textbf{bold}.}
    \label{tab:ablation_results}
    \setlength{\tabcolsep}{3pt}
    \small
    \begin{tabular*}{\linewidth}{@{\extracolsep{\fill}}l*{4}{c}@{}}
        \toprule
        & \multicolumn{2}{c}{\textbf{Fidelity} $\uparrow$}
        & \multicolumn{2}{c}{\textbf{Editability} $\uparrow$} \\
        \cmidrule(lr){2-3} \cmidrule(l){4-5}
        \textbf{Method}
        & \textbf{Shapes} & \textbf{Conn.}
        & \textbf{Shapes} & \textbf{Conn.} \\
        \midrule
        w/o SAM                         & 84.63 & 78.43 & 83.36 & 88.29 \\
        Pretrained SAM                  & 89.31 & 83.16 & 87.53 & 90.24 \\
        w/o VLM planning                & 85.92 & 86.37 & 84.68 & 89.51 \\
        Direct code construction        & 88.73 & 87.62 & 88.27 & 91.35 \\
        w/o VLM critic                  & 90.28 & 88.54 & 88.82 & 92.79 \\
        \textbf{Full model}             & \textbf{92.34} & \textbf{91.25} & \textbf{89.98} & \textbf{93.61} \\
        \bottomrule
    \end{tabular*}
\end{table}

Table~\ref{tab:ablation_results} shows that localization and planning have the largest impact. Removing SAM reduces connection Fidelity by 12.82 points, and domain adaptation accounts for 8.09 of these points over the pretrained SAM, highlighting the value of our data engine for thin primitives. Bypassing VLM planning mainly affects shapes ($-$6.42 Fidelity, $-$5.30 Editability), as fragmented proposals are reconstructed without reconstruction-task grouping. Direct code construction reduces Fidelity for both shapes and connections and lowers connection Editability by 2.26 points, indicating that explicit geometric observations also help preserve connector structure. Disabling the critic mainly reduces Fidelity while leaving Editability largely intact, confirming that visual feedback primarily improves geometric accuracy.

\subsection{Error Analysis}
\label{sec:error_analysis}

Connector appearance is the largest Fidelity loss contributor in 8 of 12 configurations (Appendix~\ref*{app:detailed_errors}). Editability failures mainly involve fragmented text, detached arrow components, and incorrect editing granularity. Figure~\ref{fig:qualitative} illustrates baseline arrow reversals (a, b), missing token grids (a), module boxes (c), or scene content (d), and overlapping labels (a, c, d). Pixel2Primitives reduces these failures; remaining errors involve connector and shape appearance, fragmented text, and rasterized geometry, with text omissions and layout errors visible in (b).

\section{Conclusion}
\label{sec:conclusion}

We presented Pixel2Primitives, which reconstructs raster scientific figures as native, editable PowerPoint objects through domain-adapted localization, critic-refined geometric observations, and numerical fitting. Our PDF-to-PPTX data engine provides 98,861 figures with editable reconstructions and over 9.1M annotated instances for domain adaptation. P2PBench evaluates visual fidelity and element-level editability with expert-verified references and executable editing operations. Experiments on PPTBench and P2PBench show consistent improvements across two backbones.

\paragraph{Limitations.}
Geometric refinement requires additional model calls, while dense or intersecting lines and complex curves remain challenging for VLM perception. The pipeline targets diagrams composed of discrete shapes, connectors, text, formulas, and image assets; data-driven statistical plots and continuous illustrations remain future work. Moreover, a figure may admit multiple valid PowerPoint reconstructions, so evaluation against our reference annotations involves some subjectivity.

\FloatBarrier

\section*{LLM Usage Statement}

\paragraph{Research use.}
LLMs and other generative AI models are components of the research pipeline and evaluation.
GLM-5.3 Flash and Qwen3.8-Max are used for figure selection, and Gemini 3.8 Flash assists element classification and grouping.
GPT-5.6 Sol and GLM-5.3 Flash serve as backbones for reconstruction and baseline comparisons, while GPT-5.6 Luna provides VLM-based evaluation.
Codex, ZCode, and Claude Code are evaluated as agent harnesses, including Claude Opus 5 and Qwen3.8-Max configurations.
SenseNova-U1.5 is used for image-asset editing, and the DrawAI baseline uses GPT-Image-2 for image generation and editing.
The roles of these tools and the experimental configurations are described in the main text and supplementary material.

\paragraph{Writing and development assistance.}
We used large language models to assist with language polishing, literature search and review, code debugging, and checking final results.
We also used GPT-6-Astra as an agent for long-horizon task execution.
OpenAI Codex assisted with \LaTeX{} editing and formatting of the manuscript, including the preparation of this statement.
The authors take full responsibility for the accuracy and integrity of the submitted content, including scientific claims, citations, code, and reported results.

{
    \small
    \bibliographystyle{ieeenat_fullname}
    \bibliography{bib/references}
}

\end{document}


\maketitlesupplementary
\appendix

\newcommand{\AppendixSection}[2]{\section{#2}\label{#1}}
\newcommand{\AppendixSubsection}[2]{\subsection{#2}\label{#1}}
\newcommand{\AppendixContent}[1]{#1}

\AppendixSection{app:data_engine}{Data Engine and Training Details}
\AppendixSubsection{app:data_sources}{Dataset Source Distribution}
\AppendixContent{
Table~\ref{tab:data_sources} summarizes the source conferences and publication years of the retained dataset.

\begin{appendixtable}
    \centering
    \caption{Source distribution of the final dataset of 98,861 scientific framework figures. Counts cover all training, validation, and test splits after filtering, instance export, and exact-duplicate removal. Years list the publication years represented in the retained figures. Percentages are rounded.}
    \label{tab:data_sources}
    \small
    \setlength{\tabcolsep}{3pt}
    \resizebox{\columnwidth}{!}{%
    \begin{tabular}{@{}llrr@{}}
        \toprule
        Conference & Years & Figures & Share (\%) \\
        \midrule
        CVPR & 2013--2026 & 20,069 & 20.30 \\
        NeurIPS/NIPS & 2001--2025 & 14,803 & 14.97 \\
        ICML & 2013--2026 & 12,475 & 12.62 \\
        ICLR & 2018--2019, 2021--2026 & 12,253 & 12.39 \\
        AAAI & 2021--2026 & 11,220 & 11.35 \\
        ECCV & 2018--2026 (biennial) & 9,423 & 9.53 \\
        ACL & 2021--2024, 2026 & 8,297 & 8.39 \\
        ICCV & 2013--2023 (biennial) & 5,942 & 6.01 \\
        EMNLP & 2021--2022, 2024 & 3,585 & 3.63 \\
        CoRL & 2021--2025 & 794 & 0.80 \\
        \midrule
        Total & --- & 98,861 & 100.00 \\
        \bottomrule
    \end{tabular}%
    }
\end{appendixtable}

}

\AppendixSubsection{app:figure_selection}{Figure Selection and Quality Filtering}
\AppendixContent{
We retain candidate figures as figure-level PDFs, preserving the drawing paths, text, embedded images, and paint order required for editable reconstruction. Figure selection involves two stages. First, category and suitability filtering retains framework figures depicting model architectures, processing pipelines, or component relationships suitable for reconstruction with native PPT primitives. Second, crop-quality filtering removes candidates containing substantial surrounding body text or truncated graphical content.

For each candidate, we record its predicted category, suitability decision, confidence, and rationale. The confidence reflects the model's estimated suitability rather than reconstruction quality or annotation accuracy. Crop-quality decisions are recorded separately to preserve the original decisions and their provenance. The retained PDFs and their raster renderings provide paired data for reconstruction and annotation.
}

\AppendixSubsection{app:element_annotation}{Drawing Object Reconstruction and Element Annotation}
\AppendixContent{
\paragraph{Source-preserving Reconstruction.}
Our structured JSON scene preserves each PDF drawing object's identifier, bounding box, transformations, geometry, style, and paint order. Text records retain the original content, font family, font size, baseline placement, and character spacing; vector records retain path commands and fill/stroke attributes. Text spans are reconstructed as editable text boxes. For fonts unsupported by PowerPoint or unavailable in the local environment, local image crops provide visual fallbacks, while the original text content and font metadata remain in the structured scene. Validated vector contours are converted into native PowerPoint presets, while unmatched paths are preserved as editable DrawingML freeforms. Formulas encoded as paths follow the same reconstruction process. Embedded raster images remain independent picture objects. All objects are mapped to the source coordinate system and stacked according to the original paint order. Render comparisons are used to identify reconstruction discrepancies, without automatic iterative repair.

\paragraph{Element Annotation.}
We first classify drawing objects using reliable native object types and geometric evidence. Gemini 3.8 Flash reviews ambiguous cases using numbered views that present each target alongside its surrounding context. For fragmented elements, deterministic rules handle common structures. Arrow grouping requires compatible paint attributes, endpoint contact, and unambiguous shaft--head ownership, while cuboid grouping uses geometric checks to identify compatible faces. Additional grouping candidates are generated from contour contact and shared-edge relationships, then verified by the VLM using isolated and contextual renderings. Bounding-box proximity alone is insufficient to establish common ownership.

Validated groups contain complete source objects, with ownership checks preventing conflicting assignments. Each accepted group becomes an annotation target while preserving its constituent records and source identifiers. Grouping changes annotation ownership without modifying the underlying geometry. Notably, combining an arrow shaft and head produces one graphical \emph{element}, whereas the larger \emph{semantic units} used in P2PBench are separately annotated by experts. The resulting structured scene supports native PPTX rendering and SVG-equivalent export while retaining source-object correspondences.

\paragraph{Annotation Hierarchy.}
Table~\ref{tab:data_taxonomy} maps annotation categories to their parent families and identifies the labels used for SAM adaptation. The hierarchy describes complete graphical elements rather than individual PDF drawing commands. It also differs from the semantic groups used for benchmark evaluation. Text and image elements remain available in the scene and reconstructed PPTX, even though they are not SAM training targets.

\begin{appendixtable}
    \centering
    \caption{Annotation taxonomy and supervision scope. The four families contain 13 categories; the line category and ten shape categories provide SAM supervision. Text and image annotations remain in the reconstructed scene.}
    \label{tab:data_taxonomy}
    \small
    \setlength{\tabcolsep}{3pt}
    \begin{tabularx}{\linewidth}{@{}l>{\raggedright\arraybackslash}Xc@{}}
        \toprule
        Family & Annotation category & \shortstack{SAM\\supervision} \\
        \midrule
        Text & Text & No \\
        \midrule
        Line & Line & Yes \\
        \midrule
        Shape & Rectangle & Yes \\
        & Circle & Yes \\
        & Ellipse & Yes \\
        & Block arrow & Yes \\
        & Polygon & Yes \\
        & Triangle & Yes \\
        & Diamond & Yes \\
        & Solid 3D shape & Yes \\
        & Grid & Yes \\
        & Other shape & Yes \\
        \midrule
        Image & Image & No \\
        \bottomrule
    \end{tabularx}
    \par\smallskip
    \raggedright
    Rounded rectangles use the rectangle training label. Line-style arrows use the line label.
\end{appendixtable}

\paragraph{Localization Targets.}
For each line or shape element, we render its constituent PDF drawing objects at the original figure resolution and threshold the alpha channel to obtain an instance mask. Bounding boxes and areas are derived from these masks, which are stored as compressed COCO run-length encodings. The annotations retain class labels, element subtypes, source identifiers, and grouping metadata. The masks preserve the original geometry, including gaps between dashed strokes. Table~\ref{tab:sam_preprocessing} reports the mask threshold and input settings. These automatically generated training annotations are distinct from the expert-verified P2PBench references.
}

\AppendixSubsection{app:sam_training}{Dataset Splits and SAM 3 Adaptation}
\AppendixContent{
We use SAM 3 as the segmentation backbone and fine-tune it on the line and shape instance annotations produced by our data engine.
\paragraph{Splits and Duplicate Control.}
We split the dataset at the paper level rather than independently assigning individual figures. Exact duplicates are identified using SHA-256 hashes of source PDFs and raster images, and papers linked by duplicate figures are assigned to the same split. After removing 11 duplicate cases, the training, validation, and test splits contain approximately $70\%/10\%/20\%$ of the figures. Table~\ref{tab:data_statistics} reports the exact counts and reconstruction quality. The quality scores compare rendered PPTX outputs with their source PDF figures; they measure the data engine's visual reconstruction rather than SAM prediction accuracy.

\begin{appendixtable}
    \centering
    \caption{Dataset size after duplicate removal and reconstruction quality. Quality scores compare rendered PPTX outputs with their source PDF figures.}
    \label{tab:data_statistics}
    \small
    \setlength{\tabcolsep}{5pt}
    \begin{tabular*}{\linewidth}{@{\extracolsep{\fill}}lrr@{}}
        \toprule
        Split & Figures & Instances \\
        \midrule
        Training & 68,995 & 6,398,709 \\
        Validation & 9,928 & 915,403 \\
        Test & 19,938 & 1,797,824 \\
        \midrule
        Total & 98,861 & 9,111,936 \\
        \bottomrule
    \end{tabular*}
    \par\medskip
    \begin{tabular*}{\linewidth}{@{\extracolsep{\fill}}ccc@{}}
        \toprule
        1-MSE & SSIM & Edge F1 \\
        \midrule
        98.73 & 92.46 & 94.75 \\
        \bottomrule
    \end{tabular*}
\end{appendixtable}

\paragraph{Optimization.}
Table~\ref{tab:sam_optimization} gives the optimization settings. We use separate learning rates for the default parameters and the vision and language backbones. Bias and layer-normalization parameters are excluded from weight decay.

\begin{appendixtable}
    \centering
    \caption{SAM optimization and checkpoint selection. Learning rates are specified separately for the default parameters and the two backbones.}
    \label{tab:sam_optimization}
    \small
    \setlength{\tabcolsep}{3pt}
    \begin{tabularx}{\linewidth}{@{}>{\raggedright\arraybackslash}p{0.46\linewidth}>{\raggedright\arraybackslash}X@{}}
        \toprule
        Setting & Value \\
        \midrule
        Optimizer & AdamW \\
        Epochs & 10 \\
        GPUs & 8 \\
        Images per GPU & 4 \\
        Gradient accumulation & 1 step \\
        Global batch size & 32 \\
        Mixed precision & bfloat16 \\
        Weight decay & 0.1 \\
        Gradient clipping norm & 0.1 \\
        No weight decay & Bias and layer normalization parameters \\
        \midrule
        Learning rate: default & $8\times10^{-5}$ \\
        Learning rate: vision backbone & $2.5\times10^{-5}$ \\
        Learning rate: language backbone & $5\times10^{-6}$ \\
        Vision layer decay & 0.9 \\
        Schedule & Inverse square root \\
        Warm-up & 600 steps \\
        Timescale & 6,000 steps \\
        Cooldown & 1,200 steps \\
        \midrule
        Checkpoint selection & Validation mask AP \\
        \bottomrule
    \end{tabularx}
\end{appendixtable}

\paragraph{Training Inputs and Targets.}
Table~\ref{tab:sam_preprocessing} lists mask generation, augmentation, and validation settings. During training, we vary image resolution and perturb box prompts under the training transform. Training jointly optimizes box, classification, instance-mask, and semantic-mask losses.

\begin{appendixtable}
    \centering
    \caption{SAM data preparation and supervision. Prompt perturbation values are reported under the training transform. Instance masks are rendered from the constituent PDF drawing objects at the original figure resolution.}
    \label{tab:sam_preprocessing}
    \small
    \setlength{\tabcolsep}{3pt}
    \begin{tabularx}{\linewidth}{@{}>{\raggedright\arraybackslash}p{0.43\linewidth}>{\raggedright\arraybackslash}X@{}}
        \toprule
        Setting & Value \\
        \midrule
        Training resize & Random square resolution, 480--1,008 pixels \\
        Padding & $1008\times1008$ \\
        Validation resolution & $1008\times1008$ \\
        RGB mean / standard deviation & 0.5 / 0.5 \\
        Box prompt noise: standard deviation & 0.1 \\
        Box prompt noise: maximum magnitude & 20 \\
        Query filtering & Exclude queries with more than 200 instances \\
        \midrule
        Mask alpha threshold & $16/255$ \\
        Mask encoding & Compressed COCO run-length encoding \\
        Box and area targets & Derived from instance masks \\
        Training losses & Box, classification, instance mask, and semantic mask \\
        \bottomrule
    \end{tabularx}
\end{appendixtable}

\paragraph{Checkpoint Selection.}
We select checkpoints using validation mask AP, reserving the test split for benchmark construction.
}

\AppendixSection{app:method_details}{Reconstruction Implementation Details}

\AppendixSubsection{app:planning_details}{Localization and Planning}
\AppendixContent{
We merge highly overlapping SAM proposals, then cluster the resulting proposals by spatial overlap. For shape proposals, both the bounding boxes and the masks must meet the intersection-over-union (IoU) threshold in Table~\ref{tab:reconstruction_settings} to merge. A cluster defines the set of candidates reviewed together by the VLM planner. Using the full figure as context, the planner discards spurious candidates, assembles fragments of the same element, and decides which elements need joint reconstruction. In a shape group, neighboring shapes can provide evidence about each other's occluded contours. In a path group, multiple connectors can refer to the same trunk or junction. Each group is passed to the corresponding reconstruction branch as a task $q_i=(b_i,c_i,d_i)$ with a refined box, category, and description. The individual shapes or paths within the group retain their identities.

For text, formulas, and image assets, the VLM first proposes coarse boxes on the full figure. Each coarse box defines an expanded local view in which the VLM refines the element box at higher effective resolution. For each crop, we record the crop window and resize transform. Predicted points and boxes are mapped back to the source figure using the inverse of that transform, so placement uses the same coordinate frame across branches.
}

\AppendixSubsection{app:critic_details}{Critic-guided Refinement}
\AppendixContent{
After the initial geometry prediction, each shape or connector task has a revision budget $T$ (Table~\ref{tab:reconstruction_settings}). The critic receives an unmarked reference crop and an aligned overlay of the current observations. The overlay identifies sampled points and shows how they form line segments, curves, and parts. For a shape, the review can locate a misplaced contour or an incorrect completion behind an occluder. For a connector, it can identify a displaced endpoint, an incorrect turn, or an incorrectly shared junction. Feedback is keyed to the observations in that overlay, so a revision can change coordinates and the arrangement of points into paths.

In the connector branch, a revised observation is validated before replacing the current one. The checks include finite coordinates, valid references to point identifiers, and continuity between successive segments within each path. A correction that fails validation leaves the previous geometry available. An accepted observation is passed to fitting. If the connector task exhausts its refinement budget, fitting uses the latest validated observation. Section~\ref{app:reconstruction_prompts} describes a recorded revision at the shared junction illustrated in Figure~\ref{fig:branching_connector_revision}.
}

\AppendixSubsection{app:geometric_fitting}{Geometric Fitting}
\AppendixContent{
\begin{figure*}[tp]
    \centering
    \includegraphics[width=\textwidth]{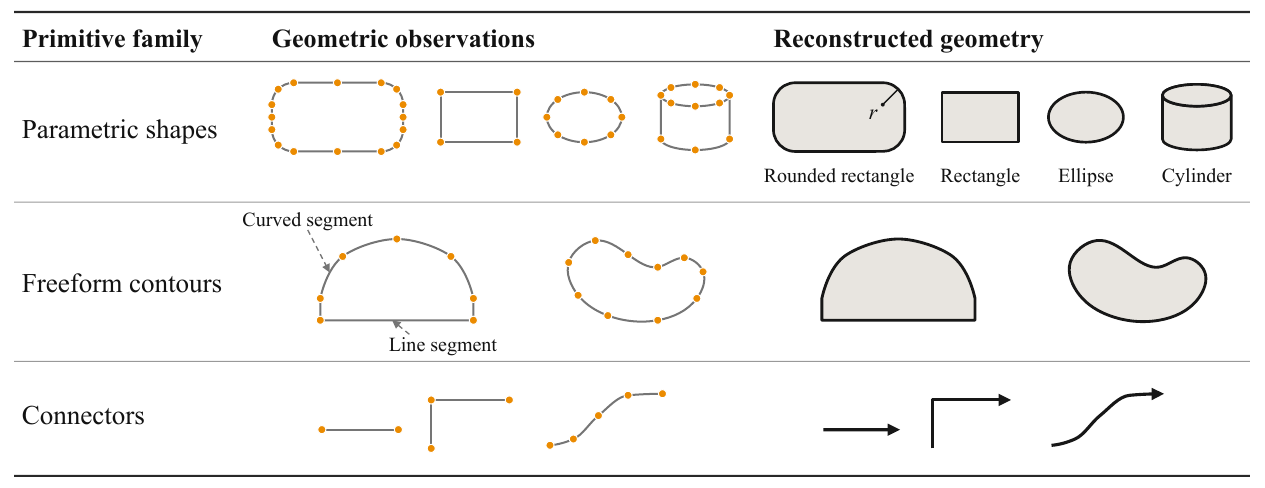}
    \caption{\textbf{From sampled points to editable geometry.} Orange dots mark samples on shape contours and connector centerlines. The top row shows the four parametric shape types used in reconstruction, with $r$ denoting the fitted corner radius of the rounded rectangle. In the middle row, the first contour has an arched upper edge, two vertical sides, and a horizontal base. The second follows a single smooth closed curve. The bottom row shows open connector paths.}
    \label{fig:geometry_primitives}
\end{figure*}

\paragraph{Shape contours.}
We fit rectangles, rounded rectangles, ellipses, and cylinders to sampled contour points (Figure~\ref{fig:geometry_primitives}). For a rectangle, we minimize the squared displacement between its four predicted and fitted corners, with positive width and height. For an ellipse or rounded rectangle, we fit its center, dimensions, and rotation to the sampled contour using robust least squares. For a rounded rectangle, the residual is the signed distance to the boundary and the corner radius is constrained to lie between zero and half the shorter side. For a cylinder, eight points on the upper rim determine its ellipse, and three points on the lower front rim determine the extrusion depth. The top face and the body share the eight upper-rim samples. Occlusion flags identify the portions of a contour completed from context. These portions remain part of the full shape, so its geometry can be edited independently of the covering objects. Figure~\ref{fig:occluded_sheets} illustrates this property by moving the front sheet in a reconstructed stack.

\begin{figure*}[b]
    \centering
    \includegraphics[width=\textwidth]{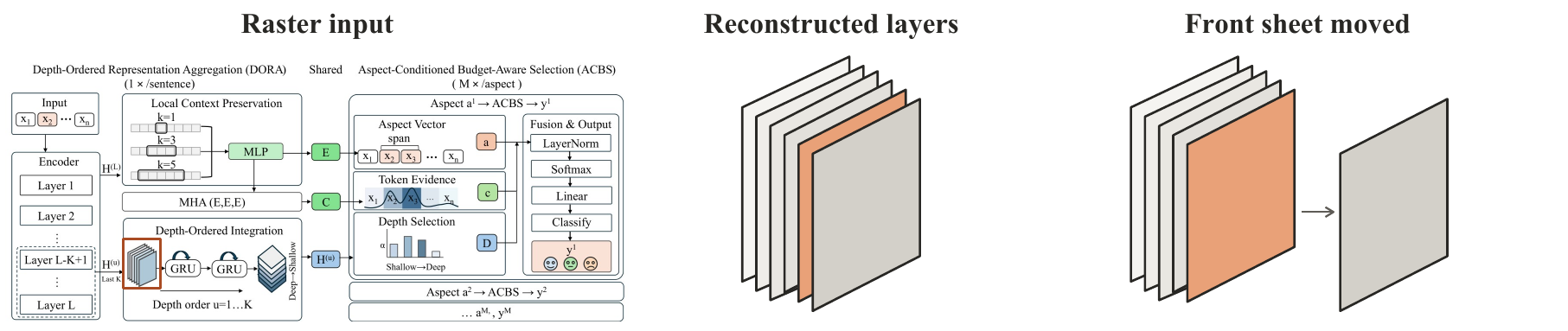}
    \caption{\textbf{Editing overlapping shapes.} The box in the raster input marks a stack of six sheets. Moving only the front sheet to the right reveals the complete outline of the orange sheet behind it.}
    \label{fig:occluded_sheets}
\end{figure*}

\paragraph{Paths and junctions.}
A straight segment is determined by its two endpoints. For a curved segment, the constructor parameterizes the ordered on-curve samples by cumulative chord length, interpolates them, and converts the resulting cubic pieces to B\'ezier commands. When a closed contour consists of a single curved segment, we use periodic cubic interpolation so the tangent is continuous where the curve closes. For mixed contours, the predicted segmentation determines where straight and curved pieces meet. Incident paths use the same coordinates at a shared point identifier while retaining separate path identities. Parameterized shapes map to PowerPoint presets where supported, and other contours map to editable freeform paths. For connectors, the samples follow the centerline, and each fitted path carries its own endpoint styles.
}

\AppendixSubsection{app:connector_recovery}{Missing-connector Recovery and Path Reconciliation}
\AppendixContent{
\paragraph{Missing-connector recovery.}
After the initial connector reconstruction, we compare the reference figure with the current path overlay to identify candidates for missed arrows, standalone lines, or branches. We review each candidate in a local crop alongside the reconstructed paths in that region. The VLM checks whether the reference contains a distinct connection and whether an existing path already represents it. Confirmed omissions are localized as new tasks and passed through the connector reconstruction branch. This pass adds paths to the current reconstruction.

\paragraph{Path reconciliation.}
We rescale image coordinates to a common long side and sample each path's centerline. We select two paths for joint review when their centerlines stay close and their local tangents align over a continuous span on each path (Table~\ref{tab:reconstruction_settings}). Attached paths can be included in the same review so that a revision preserves their shared junction. The VLM compares the group with the corresponding reference crop and can reorganize the selected paths to remove a repeated stroke, draw a shared trunk once, or consolidate segments that form one visible connection. The review preserves distinct parallel strokes, genuine branches, endpoints, and arrowhead assignments. Validated revisions replace the selected paths as a group.
}

\AppendixSubsection{app:reconstruction_prompts}{Reconstruction Prompts and Worked Example}
\AppendixContent{
\begin{figure*}[tp]
    \centering
    \includegraphics[width=\textwidth]{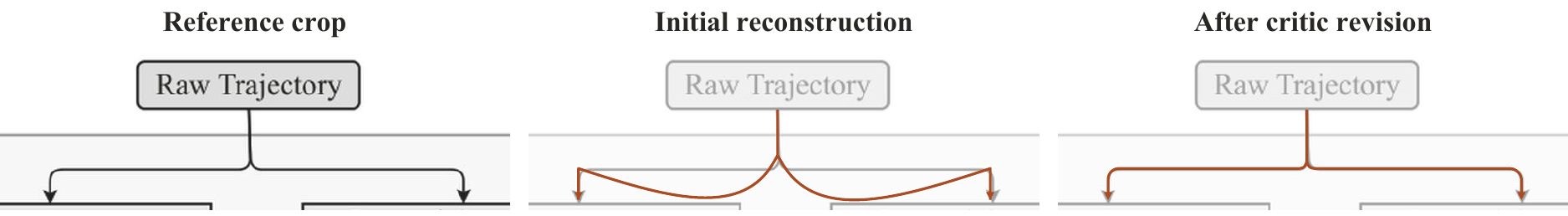}
    \caption{\textbf{Critic-guided revision of a branching connector.} The fitted paths (orange) are overlaid on the same reference crop. Both branches initially bow below the horizontal strokes. After one revision, each leaves the shared junction through a short bend and follows the corresponding stroke.}
    \label{fig:branching_connector_revision}
\end{figure*}

\paragraph{Prompt summaries.}
The planner is asked to identify the elements supported by a proposal group in the context of the full figure and return a box, category, and description for each task. The geometry observation prompt asks the model to trace the target in crop coordinates and return indexed points and ordered path segments. For connectors, the response uses a point table with entries of the form $[\mathrm{id},x,y]$. Each path is a list of typed segments whose point references distinguish straight spans from curved spans. The critic prompt asks the model to compare the indexed overlay with the reference crop, then accept the current observation or identify a specific correction. A connector correction returns the revised point table and path structure together.

\paragraph{Branching connector.}
Figure~\ref{fig:branching_connector_revision} shows a vertical trunk with two outgoing branches in a recorded reconstruction. The trunk ends at $p_2$ and both branches begin at $p_2=(517.0,143.0)$ in crop pixel coordinates. Each branch initially turns away from the junction through a curve that spans most of its horizontal run. The critic revision moves the junction to $(517.0,151.1)$ and adds a sample on each elbow. The revised paths use a short curve at each elbow followed by a straight horizontal segment. The trunk and both branches still refer to one junction, so the revised fitted paths meet at the same point.
}

\AppendixSection{app:benchmark_details}{P2PBench Construction and Evaluation}

\AppendixSubsection{app:expert_annotation}{Expert Annotation and Difficulty Assignment}
\AppendixContent{

Four experts independently rate 500 candidate figures along six dimensions: element count, connection complexity, geometric complexity, layering and occlusion, small-element count, and style complexity. Each dimension is scored on a three-level scale $\{0,1,2\}$. For figure $k$, let $r_{kjm}$ denote expert $j$'s rating on dimension $m$. The aggregated difficulty score is
\begin{equation}
    D_k=\sum_{m=1}^{6}\left(\frac{1}{4}\sum_{j=1}^{4}r_{kjm}\right),
    \qquad D_k\in[0,12].
\end{equation}
Figures are classified as easy ($D_k<6$), medium ($6\leq D_k<9$), or hard ($D_k\geq9$). We select 50 figures from each difficulty level, ensuring balanced difficulty and diverse graphical content, including basic PPT shapes, icons, 3D illustrations, and biological structures.

Experts verify the reconstructed PowerPoint references and supplement the element annotations with semantic-unit groupings and connection relationships. A semantic unit may contain multiple elements, such as the circles and lines forming a neural network. Group membership, rather than bounding-box inclusion, determines which elements belong to a unit. Connections specify linked objects and directions. These annotations establish evaluation targets independently of predicted reconstructions.
}

\AppendixSubsection{app:fidelity_protocol}{Fidelity Evaluation Protocol}
\AppendixContent{
All three category-specific Fidelity judges use GPT-5.6 Luna with high reasoning effort and produce structured unit-level decisions. Each judge receives the reference and reconstructed figures, the target's GT location and category-specific metadata, and corresponding local crops. Full-image context helps distinguish displaced elements from missing ones, while annotation overlays are provided separately from clean visual evidence.

\paragraph{Text.}
The judge evaluates text content, layout, legibility, and appearance, including mathematical notation where applicable. Missing or incorrect characters and mathematical roles fail the check. Case-only differences, equivalent typographic ligatures, and minor rendering variations that preserve readability are tolerated. Formula evaluation distinguishes ordinary characters, superscripts, subscripts, and accents.

\paragraph{Connections.}
The reference specifies the source and target objects, direction, path topology, and appearance. All five checks must pass for a connection to receive a score of 1. The judge uses full-image context, localized comparisons, GT location markers, and enlarged details. Endpoint matching requires the correct physical objects rather than similarly named nodes elsewhere. Minor variations in stroke width, arrowhead size, color shade, and dash spacing are tolerated, whereas incorrect topology or direction, detached endpoints, and solid-versus-dashed substitutions are rejected. Undirected lines are not assigned directions solely from metadata endpoint ordering.

\paragraph{Shape Groups and Images.}
The judge receives the verified constituent inventory and highlighted semantic-unit region, together with clean full-image and local comparisons. It evaluates correspondence, constituent structure, appearance, and layout or visibility. Group membership defines the evaluated content, excluding unrelated elements that merely overlap the bounding box. Genuine occlusion is respected, while missing components, incorrect icon identities, and substituted images fail the corresponding checks.
}

\AppendixSubsection{app:object_matching}{Object Matching and Structural Validation}
\AppendixContent{
The evaluator parses each predicted artifact into an object inventory containing native identifiers, types, bounds, text, grouping relationships, and relevant properties. A VLM matches each GT unit to the predicted objects using spatial, semantic, and visual evidence. Correspondences are fixed before editing operations are generated. Missing counterparts receive zero.

Structural validation checks whether matched objects preserve the required native representations and editing granularity. Text must retain the reference text-host granularity rather than being fragmented across word- or character-level boxes. Formulas must preserve the required native mathematical roles. Arrow shafts and arrowheads must form a single editable unit rather than being represented as separate objects. Block arrows must have an independently editable native counterpart.

For shape units, validation checks constituent ownership and editable granularity without requiring an entire semantic unit to form a single PowerPoint group or match the exact PDF drawing-object count. Multi-face solids must retain coherent grouped structures, while larger semantic units may contain independently editable constituents. Replacing reference vector geometry with raster images fails structural validation, whereas reference image assets are evaluated as images. Units failing structural validation receive zero Editability before operation testing.
}

\AppendixSubsection{app:edit_operations}{Category-specific Edit Operations}
\AppendixContent{
Table~\ref{tab:edit_operations} summarizes the tested editing operations. Each task specifies a reference unit, its matched native objects, the requested operation, and applicable structural roles. Conditional operations are tested only when applicable to the reference content and representation. Required operations that cannot be executed successfully receive zero.

\begin{appendixtable}
    \centering
    \caption{Independent edit-operation families. Conditional probes depend on the target's notation, geometry, and native representation. Arrow reversal is excluded.}
    \label{tab:edit_operations}
    \small
    \setlength{\tabcolsep}{4pt}
    \begin{tabular}{@{}p{0.16\columnwidth}p{0.80\columnwidth}@{}}
        \toprule
        Object & Edit operations \\
        \midrule
        Text & Replace content; change color, font family, font size, and position; test multiline content where applicable. \\
        Formula & Replace content; change color, size, position, and scale; edit upper/lower marks and applicable fraction structure. \\
        Line or arrow & Change color, stroke width, dash pattern, and endpoints; change arrowhead shape/size for arrows; edit curve control points where applicable. \\
        Block arrow & Change width, height, fill color, outline color, head geometry, and neck geometry. \\
        Shape & Change fill color, outline color, outline width, width, and height; test fill opacity and corner radius where applicable. \\
        Image & Replace image content; crop; change width, height, and position. \\
        \bottomrule
    \end{tabular}
\end{appendixtable}

}

\AppendixSubsection{app:edit_execution}{Edit Operation Execution and Success Criteria}
\AppendixContent{
\paragraph{Edit Execution.}
For PPTX outputs, the evaluator uses the frozen object correspondence to select targets and applies editing operations through LibreOffice's UNO interface. Each operation starts from an unchanged copy of the reconstructed presentation to prevent interference between tests. The edited file is saved, reopened, and rendered, while the original prediction remains unchanged. This evaluates actual editing behavior rather than inferring editability from object types or visual appearance.

\paragraph{Success Verification.}
An operation succeeds only if the requested native change persists after reopening, produces the expected observable effect, and preserves unrelated objects. Verification combines native properties and document structure with before-and-after renderings. Text edits are checked through text ranges and formatting properties, while geometric edits are verified through native shape properties and bounds.

No-edit save-and-reopen controls distinguish rendering variations from actual modifications. When visibility is ambiguous, isolated-target and contrasting-background tests help determine whether occlusion or low contrast hides a valid change. Non-target geometry and appearance are also checked to detect unintended modifications.

Unsupported operations, failed persistence checks, unintended edits, and completed probes without verifiable effects receive zero. 

Operation scores are averaged within each edit target and then across targets within the semantic unit. Structural validation is applied once, without an additional structural multiplier.
}

\AppendixSubsection{app:metric_implementation}{Rendered-image Metrics and Score Aggregation}
\AppendixContent{
Rendered-image metrics compare complete aligned canvases, including background regions. Transparent pixels are composited over white. Both images must have identical dimensions; when resizing is required, the prediction is resized using Lanczos interpolation, and the conversion is recorded. No additional image registration is performed.

With RGB values normalized to $[0,1]$, the pixel similarity score is
\begin{equation}
    100\left(1-\frac{1}{3HW}\sum_{x,y,c}
    (I_{xyc}-\widehat{I}_{xyc})^2\right).
\end{equation}
SSIM is computed using a uniform $7\times7$ window and averaged across RGB channels. For Edge F1, RGB-mean grayscale images are smoothed with a $5\times5$ Gaussian kernel before Canny edge detection using thresholds of 50 and 100. An edge pixel matches if the other edge map contains an edge pixel within a Chebyshev distance of one pixel. We implement this tolerance by dilating each binary edge map once with a $3\times3$ all-ones kernel. Precision is the fraction of predicted edge pixels covered by the dilated reference map, and recall is the fraction of reference edge pixels covered by the dilated prediction map. Their harmonic mean is multiplied by 100. Two empty edge maps receive a score of 100; if only one map is empty, the score is zero.

For semantic metrics, the reference annotations determine the evaluated units in each category and difficulty level. Unit-level Fidelity and Editability are defined in the main paper. The number of operations or constituent objects does not affect a unit's aggregation weight. Conditional operations are averaged within their respective targets, while excluded operations contribute neither successes nor denominator terms.

Within a case and category, each unit has equal weight regardless of its number of operations or constituent objects. Cases likewise have equal weight within each difficulty level regardless of their unit counts. For unit-level Editability, conditional operations are averaged within their respective targets, while excluded operations contribute neither successes nor denominator terms.

}

\AppendixSection{app:experiment_details}{Experimental Implementation Details}

\AppendixSubsection{app:baseline_configuration}{Baseline, Harness, and Backbone Configurations}
\AppendixContent{
On P2PBench, we evaluate DrawAI, AutoFigure-Edit, CraftEditor, and Pixel2Primitives with GPT-5.6 Sol and GLM-5.3 Flash. The four harness--backbone configurations are Codex (GPT-5.6 Sol), ZCode (GLM-5.3 Flash), Claude Code (Opus 5), and Claude Code (Qwen3.8-Max). Reference PPTs and semantic annotations are reserved exclusively for evaluation. Reconstruction backbones are configured separately from the GPT-5.6 Luna judge used for evaluation. Table~\ref{tab:reconstruction_settings} summarizes the inference and geometry settings for Pixel2Primitives.

\begin{appendixtable}
    \centering
    \caption{Pixel2Primitives reconstruction settings. Path lengths and distances are measured in pixels after rescaling the image. $L$ denotes the length of the shorter path.}
    \label{tab:reconstruction_settings}
    \small
    \setlength{\tabcolsep}{3pt}
    \begin{tabular*}{\linewidth}{@{}l@{\extracolsep{\fill}}r@{}}
        \toprule
        Parameter & Value \\
        \midrule
        \multicolumn{2}{@{}l}{\textbf{GLM-5.3 Flash inference}} \\
        Temperature & 0.1 \\
        Maximum context length & 113k tokens \\
        Timeout per request & 1,800 s \\
        \midrule
        \multicolumn{2}{@{}l}{\textbf{Shape proposal merging}} \\
        Box IoU and mask IoU & $\geq 0.82$ each \\
        \midrule
        \multicolumn{2}{@{}l}{\textbf{Geometry critic (shapes and connectors)}} \\
        Revision budget ($T$) & 1 per task \\
        \midrule
        \multicolumn{2}{@{}l}{\textbf{Connector path reconciliation}} \\
        Rescaled image long side & 2,048 px \\
        Target sampling interval & 2 px \\
        Maximum centerline distance & 12 px \\
        Local tangent alignment & $|\cos\theta|\geq 0.92$ \\
        Minimum continuous span & $\max(5,\min(26.4,0.55L))$ px \\
        \bottomrule
    \end{tabular*}
\end{appendixtable}

For DrawAI, we use the official workflow, retaining its SAM, OCR, asset selection, SVG generation, and SVG-to-PPT stages while replacing the language-model backbone. Its image generation and editing interface uses GPT-Image-2. AutoFigure-Edit retains its original staged SVG reconstruction workflow, with model-specific resources and adapters supporting the selected backbone. Fidelity evaluation uses the rendered final artifact, ensuring consistency between visual assessment and object inspection.

\paragraph{PPTBench Evaluation Protocol.}
PPTBench is designed to evaluate coding models paired with general-purpose agent harnesses. It contains 500 scientific diagram reconstruction tasks spanning 50 arXiv primary categories grouped into 10 domains. The standard harness provides the reference image and, where available, separate approved raster assets that must be visibly embedded in the output with their original file bytes.

AutoFigure-Edit and Pixel2Primitives are specialized reconstruction pipelines that take only the reference image. Enforcing exact asset reuse would require supplying separate files outside the pipelines' native input interface. The phrase “image gate disabled” in the main paper refers specifically to relaxing the requirement that approved raster assets be visibly reused byte-for-byte. Reference-copy detection remains enabled on all 500 tasks. This adaptation allows us to evaluate both methods on the full benchmark under both backbones and affects only the 83 tasks (16.6\%) with approved raster assets. The other 417 tasks follow the original protocol in full. The semantic and rendering gates and the original Layout, Text, and Graphics scoring rules apply to all 500 tasks.

}

\AppendixSubsection{app:svg_adaptation}{Evaluation Adaptations for SVG Outputs}
\AppendixContent{
AutoFigure-Edit and CraftEditor are evaluated in their native SVG format. Fidelity is assessed using rendered SVG images under the same reference units and category-specific criteria as PPTX outputs. For Editability, we extract native SVG elements, groups, text, styles, and endpoint markers, using Inkscape to identify selectable objects and their geometric bounds. Reference units are matched to this SVG inventory rather than PowerPoint objects.

Editing operations are performed on independent SVG copies, which are saved, reparsed, and rendered using CairoSVG. A successful operation must preserve the requested modification, leave unrelated elements unchanged, and produce verifiable visual changes. Shared marker definitions are isolated when editing individual connectors to prevent unintended changes to other arrows. Text and vector geometry are subject to the same structural granularity and raster-substitution checks, while original image assets support applicable image-editing operations.
}

\AppendixContent{

\begin{figure*}[tp]
    \centering
    \includegraphics[width=\textwidth,pagebox=cropbox]{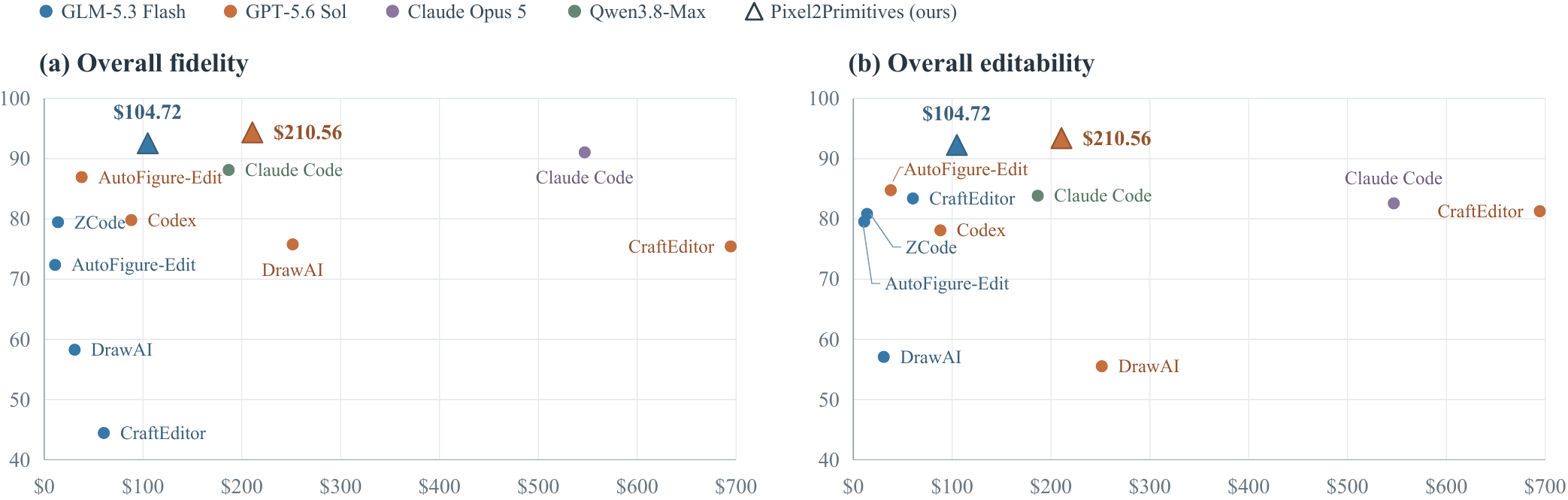}
    \caption{\textbf{Reconstruction cost and quality on P2PBench.} Panels (a) and (b) show overall fidelity and editability, respectively, against the total cost of reconstructing 150 figures.}
    \label{fig:p2p_cost_quality}
\end{figure*}

\begin{table*}[tp]
    \centering
    \caption{Detailed P2PBench results by difficulty and semantic category. Panels (a) and (b) report Fidelity and Editability, respectively. All models use high reasoning effort. Scores are on a 0--100 scale. Best results in each column are in \textbf{bold}.}
    \label{tab:p2p_benchmark_detailed}
    \footnotesize
    \renewcommand{\arraystretch}{1.0}
    \setlength{\tabcolsep}{3pt}
    \begin{tabular*}{\textwidth}{@{\extracolsep{\fill}}l*{9}{r}@{}}
        \toprule
        \multicolumn{10}{c}{\small\textbf{(a) Fidelity} $\uparrow$} \\
        \midrule
        Method / Harness (Backbone) & \multicolumn{3}{c}{Easy} & \multicolumn{3}{c}{Medium} & \multicolumn{3}{c}{Hard} \\
        \cmidrule(lr){2-4} \cmidrule(lr){5-7} \cmidrule(l){8-10}
        & Text & Conn. & Shapes & Text & Conn. & Shapes & Text & Conn. & Shapes \\
        \midrule
        DrawAI (GPT-5.6 Sol) & 86.06 & 83.04 & 90.33 & 82.43 & 60.26 & 82.22 & 74.20 & 53.12 & 70.30 \\
        DrawAI (GLM-5.3 Flash) & 68.65 & 63.07 & 79.72 & 63.52 & 41.09 & 61.31 & 59.62 & 33.78 & 53.80 \\
        AutoFigure-Edit (GPT-5.6 Sol) & 95.16 & 94.21 & 87.75 & 92.71 & 83.20 & 83.15 & 91.47 & 77.19 & 77.52 \\
        AutoFigure-Edit (GLM-5.3 Flash) & 89.57 & 66.71 & 62.20 & 87.29 & 58.77 & 63.76 & 89.47 & 66.36 & 67.09 \\
        CraftEditor (GPT-5.6 Sol) & 87.06 & 82.06 & 81.57 & 84.88 & 59.90 & 73.40 & 85.11 & 57.00 & 67.85 \\
        CraftEditor (GLM-5.3 Flash) & 64.22 & 52.81 & 29.72 & 67.32 & 38.74 & 25.66 & 64.78 & 35.43 & 21.49 \\
        \midrule
        Codex (GPT-5.6 Sol) & 86.22 & 84.18 & 87.15 & 86.88 & 70.95 & 85.25 & 82.44 & 62.34 & 72.75 \\
        ZCode (GLM-5.3 Flash) & 89.23 & 80.16 & 88.92 & 87.45 & 74.75 & 79.97 & 81.12 & 61.46 & 71.99 \\
        Claude Code (Opus 5) & 94.23 & 90.48 & 93.72 & \textbf{93.90} & 82.60 & 91.74 & 94.60 & 87.20 & 90.89 \\
        Claude Code (Qwen3.8-Max) & 90.04 & 84.03 & 93.59 & 90.05 & 82.86 & 91.58 & 91.23 & 81.60 & 88.09 \\
        \midrule
        Pixel2Primitives (GPT-5.6 Sol) & \textbf{95.69} & \textbf{94.51} & 96.10 & 93.66 & \textbf{93.76} & \textbf{94.37} & \textbf{94.75} & \textbf{92.58} & \textbf{93.80} \\
        Pixel2Primitives (GLM-5.3 Flash) & 95.43 & 93.30 & \textbf{96.20} & 92.90 & 90.99 & 90.68 & 93.86 & 89.45 & 90.13 \\
        \bottomrule
    \end{tabular*}

    \par\medskip

    \begin{tabular*}{\textwidth}{@{\extracolsep{\fill}}l*{9}{r}@{}}
        \toprule
        \multicolumn{10}{c}{\small\textbf{(b) Editability} $\uparrow$} \\
        \midrule
        Method / Harness (Backbone) & \multicolumn{3}{c}{Easy} & \multicolumn{3}{c}{Medium} & \multicolumn{3}{c}{Hard} \\
        \cmidrule(lr){2-4} \cmidrule(lr){5-7} \cmidrule(l){8-10}
        & Text & Conn. & Shapes & Text & Conn. & Shapes & Text & Conn. & Shapes \\
        \midrule
        DrawAI (GPT-5.6 Sol) & 76.04 & 6.93 & 92.56 & 76.07 & 4.73 & 85.32 & 71.55 & 5.10 & 81.55 \\
        DrawAI (GLM-5.3 Flash) & 72.91 & 7.92 & 90.74 & 78.85 & 5.74 & 88.26 & 75.72 & 6.69 & 86.99 \\
        AutoFigure-Edit (GPT-5.6 Sol) & 89.76 & 77.03 & 77.54 & 93.30 & 88.11 & 82.80 & 89.10 & 87.12 & 78.05 \\
        AutoFigure-Edit (GLM-5.3 Flash) & \textbf{95.86} & 87.04 & 81.71 & 86.79 & 84.21 & 76.08 & 88.36 & 58.27 & 57.53 \\
        CraftEditor (GPT-5.6 Sol) & 80.78 & 85.83 & 73.33 & 87.60 & 87.46 & 74.08 & 81.19 & 83.95 & 77.17 \\
        CraftEditor (GLM-5.3 Flash) & 88.65 & 89.01 & 79.23 & 90.53 & 85.91 & 80.61 & 83.12 & 76.93 & 76.49 \\
        \midrule
        Codex (GPT-5.6 Sol) & 87.40 & 79.84 & 65.12 & 84.24 & 83.47 & 68.07 & 82.59 & 76.92 & 75.21 \\
        ZCode (GLM-5.3 Flash) & 95.07 & 89.63 & 49.22 & 94.76 & 84.71 & 69.39 & 92.04 & 83.84 & 68.73 \\
        Claude Code (Opus 5) & 91.90 & 87.45 & 58.90 & \textbf{95.06} & 89.53 & 70.44 & 87.35 & 83.83 & 78.74 \\
        Claude Code (Qwen3.8-Max) & 95.15 & 75.09 & 67.61 & 93.62 & 88.75 & 75.06 & 91.06 & 86.82 & 81.42 \\
        \midrule
        Pixel2Primitives (GPT-5.6 Sol) & 94.99 & 95.65 & \textbf{92.88} & 94.71 & \textbf{94.72} & \textbf{92.53} & \textbf{92.57} & \textbf{91.66} & \textbf{90.89} \\
        Pixel2Primitives (GLM-5.3 Flash) & 94.76 & \textbf{95.77} & 91.62 & 93.82 & 94.63 & 90.30 & 91.01 & 90.44 & 88.01 \\
        \bottomrule
    \end{tabular*}
\end{table*}

\newpage
}
\AppendixSection{app:p2p_detailed_results}{Detailed P2PBench Results}
\AppendixContent{

Figure~\ref{fig:p2p_cost_quality} shows that Pixel2Primitives exceeds 92 on both metrics with GLM-5.3 Flash (\$104.72) and achieves the highest scores with GPT-5.6 Sol (\$210.56).

Table~\ref{tab:p2p_benchmark_detailed} presents the detailed Fidelity and Editability results across difficulty levels and semantic categories.

\paragraph{Impact of Figure Difficulty.}
Reconstruction performance generally declines with increasing figure difficulty. For Pixel2Primitives (GPT-5.6 Sol), Overall Fidelity decreases from 95.43 on easy figures to 93.71 on hard figures, while Editability drops from 94.51 to 91.71. With GLM-5.3 Flash, the corresponding declines are larger, reaching 3.83 and 4.23 points, respectively. These results suggest that increasing graphical complexity poses greater challenges, particularly for preserving native editability.

\paragraph{Connection Reconstruction.}
Connections are particularly sensitive to figure complexity. From easy to hard figures, connection Fidelity drops from 83.04 to 53.12 for DrawAI (GPT-5.6 Sol) and from 94.21 to 77.19 for AutoFigure-Edit (GPT-5.6 Sol). In contrast, Pixel2Primitives (GPT-5.6 Sol) maintains connection Fidelity above 92 across all difficulty levels, demonstrating greater robustness in recovering complex graphical relationships.

\paragraph{Performance on Hard Figures.}
Pixel2Primitives maintains strong performance on challenging figures. On the hard subset, its GPT-5.6 Sol configuration achieves the highest Fidelity and Editability scores across all three categories, including connection Fidelity of 92.58 and Editability of 91.66. These results further demonstrate the effectiveness of our geometry-aware framework in handling complex scientific figures.
}

\AppendixSection{app:detailed_errors}{Detailed Error Attribution}

\AppendixSubsection{app:attribution_protocol}{Attribution Protocol and Evaluation Limitations}
\AppendixContent{
We report the three largest contributors to Fidelity and Editability loss for each method. Total Loss is computed as 100 minus the macro-averaged score across text, connections, and shapes. Each contribution is expressed in percentage points (pp). For Fidelity, the loss of a failed unit is equally distributed among its failed checks. For Editability, structural failures contribute the full unit loss, while failures after passing structural validation are distributed across applicable edit operations. This attribution avoids double-counting, with remaining losses attributed to causes outside the top three.

The attribution labels correspond to specific evaluation checks rather than mutually exclusive visual failure types. A single reconstruction issue may affect multiple checks, and some correspondence-related losses reflect evaluator uncertainty rather than confirmed artifact defects.

We additionally inspect representative reconstructions to identify recurring failure patterns. These qualitative observations complement the quantitative attribution but do not represent independently measured cause frequencies. Some attribution labels reflect evaluation limitations rather than verified reconstruction defects. In particular, unresolved object matches indicate uncertain correspondence, while unsupported evaluator operations indicate missing support in the evaluation adapter.
}

\AppendixSubsection{app:fidelity_errors}{Fidelity Error Patterns}
\AppendixContent{

\begin{table*}[tp]
    \centering
    \caption{Top three recorded causes of Fidelity loss on P2PBench. Losses are measured in percentage points (pp), with equal weighting across text, connections, and shapes.}
    \label{tab:app_fidelity_top3}
    \setlength{\tabcolsep}{3.5pt}
    \scriptsize
    \resizebox{\textwidth}{!}{%
    \begin{tabular}{@{}lrlrlrlr@{}}
        \toprule
        Method & Total Loss & Top-1 Cause & Loss & Top-2 Cause & Loss & Top-3 Cause & Loss \\
        \midrule
        DrawAI (GPT-5.6 Sol) & 24.23 & Connector appearance & 5.44 & Text typography/layout & 3.27 & Arrow direction & 2.79 \\
        DrawAI (GLM-5.3 Flash) & 41.72 & Connector appearance & 9.06 & Text typography/layout & 6.21 & Shape appearance & 4.78 \\
        AutoFigure-Edit (GPT-5.6 Sol) & 13.07 & Shape structure/content & 2.78 & Shape appearance & 2.17 & Connector appearance & 2.00 \\
        AutoFigure-Edit (GLM-5.3 Flash) & 27.64 & Shape structure/content & 6.47 & Connector appearance & 4.06 & Shape appearance & 3.00 \\
        CraftEditor (GPT-5.6 Sol) & 24.57 & Shape structure/content & 4.47 & Connector appearance & 4.36 & Shape appearance & 3.07 \\
        CraftEditor (GLM-5.3 Flash) & 55.54 & Shape appearance & 10.64 & Shape structure/content & 9.76 & Text typography/layout & 9.17 \\
        \midrule
        Codex (GPT-5.6 Sol) & 20.20 & Connector appearance & 4.16 & Shape structure/content & 3.29 & Text typography/layout & 2.66 \\
        ZCode (GLM-5.3 Flash) & 20.55 & Connector appearance & 3.83 & Text typography/layout & 2.92 & Shape appearance & 2.80 \\
        Claude Code (Opus 5) & 8.96 & Connector appearance & 2.39 & Shape appearance & 1.41 & Text typography/layout & 1.05 \\
        Claude Code (Qwen3.8-Max) & 11.88 & Connector appearance & 2.41 & Text typography/layout & 1.77 & Shape structure/content & 1.52 \\
        \midrule
        Ours (GPT-5.6 Sol) & 5.64 & Connector appearance & 1.43 & Shape structure/content & 0.78 & Shape appearance & 0.72 \\
        Ours (GLM-5.3 Flash) & 7.45 & Connector appearance & 1.61 & Shape appearance & 1.54 & Shape structure/content & 1.01 \\
        \bottomrule
    \end{tabular}%
    }
\end{table*}

Table~\ref{tab:app_fidelity_top3} summarizes the dominant causes of Fidelity loss. Connector appearance is the largest contributor in 8 of the 12 configurations, highlighting the difficulty of reconstructing thin lines, arrowheads, and fine-grained connector styles. Errors in arrow direction, endpoint attachment, and path topology can further alter the relationships encoded by scientific figures.

For SVG-based methods such as AutoFigure-Edit and CraftEditor, we observe that embedded images and icons are often redrawn as vector graphics rather than preserved in their original form. Such reconstructions may change the visual identity or constituent structure of graphical components, contributing to the \emph{Shape appearance} and \emph{Shape structure/content} losses in the table. In graph-like figures, these methods may also alter edge connectivity or arrow directions, resulting in connection-related Fidelity failures even when the overall layout appears similar.

Text errors mainly involve typography, layout, and content mismatches. Pixel2Primitives reduces these losses substantially, with its remaining errors primarily involving connector appearance and shape-related details.

}

\AppendixSubsection{app:editability_errors}{Editability Error Patterns}
\AppendixContent{

\begin{table*}[b]
    \centering
    \caption{Top three recorded causes of Editability loss on P2PBench. Losses are measured in percentage points (pp), with equal weighting across text, connections, and shapes.}
    \label{tab:app_editability_top3}
    \setlength{\tabcolsep}{3.5pt}
    \scriptsize
    \resizebox{\textwidth}{!}{%
    \begin{tabular}{@{}lrlrlrlr@{}}
        \toprule
        Method & Total Loss & Top-1 Cause & Loss & Top-2 Cause & Loss & Top-3 Cause & Loss \\
        \midrule
        DrawAI (GPT-5.6 Sol) & 44.46 & Over-segmented arrows & 23.85 & Missing superscript/subscript roles & 4.31 & Detached arrow components & 3.54 \\
        DrawAI (GLM-5.3 Flash) & 42.91 & Over-segmented arrows & 24.47 & Fragmented/non-native text & 3.93 & Detached arrow components & 3.42 \\
        AutoFigure-Edit (GPT-5.6 Sol) & 15.24 & Detached arrow components & 3.28 & No matched native object & 2.31 & Unresolved object matching & 2.14 \\
        AutoFigure-Edit (GLM-5.3 Flash) & 20.46 & Unresolved object matching & 9.18 & No matched native object & 3.75 & Detached arrow components & 1.86 \\
        CraftEditor (GPT-5.6 Sol) & 18.73 & Detached arrow components & 2.99 & Missing superscript/subscript roles & 2.81 & No matched native object & 2.72 \\
        CraftEditor (GLM-5.3 Flash) & 16.61 & No matched native object & 4.11 & Ungrouped 3D components & 1.76 & Missing superscript/subscript roles & 1.57 \\
        \midrule
        Codex (GPT-5.6 Sol) & 21.90 & Unresolved object matching & 4.81 & Missing superscript/subscript roles & 3.31 & Non-native connector structure & 2.87 \\
        ZCode (GLM-5.3 Flash) & 19.18 & Unresolved object matching & 6.00 & No matched native object & 2.84 & Ungrouped 3D components & 1.98 \\
        Claude Code (Opus 5) & 17.42 & Unresolved object matching & 3.99 & Fragmented/non-native text & 2.52 & No matched native object & 2.45 \\
        Claude Code (Qwen3.8-Max) & 16.16 & Detached arrow components & 2.92 & Unresolved object matching & 2.53 & Ungrouped 3D components & 2.42 \\
        \midrule
        Ours (GPT-5.6 Sol) & 6.60 & Fragmented/non-native text & 1.61 & Rasterized geometry & 1.18 & Unsupported evaluator operation & 0.83 \\
        Ours (GLM-5.3 Flash) & 7.74 & Rasterized geometry & 2.08 & Fragmented/non-native text & 1.82 & Unsupported evaluator operation & 0.78 \\
        \bottomrule
    \end{tabular}%
    }
\end{table*}

Table~\ref{tab:app_editability_top3} summarizes the dominant causes of Editability loss. Unlike Fidelity, Editability depends on preserving appropriate native object structures and editing granularity. We further examine how representative reconstruction failures correspond to the recorded attribution categories.

\paragraph{DrawAI.}
DrawAI frequently reconstructs arrows with separately represented shafts and arrowheads rather than coherent native connectors. These cases contribute to \emph{Detached arrow components}, while \emph{Over-segmented arrows} records cases where the number of arrow segments exceeds the reference. DrawAI also struggles with mathematical expressions, often representing superscripts and subscripts using separate text boxes instead of native mathematical structures. Such cases correspond to \emph{Fragmented/non-native text} and \emph{Missing superscript/subscript roles}, contributing to its low connection and text Editability.

\paragraph{SVG-based Methods.}
AutoFigure-Edit and CraftEditor often reconstruct graphical components as SVG paths whose segmentation differs from the reference objects. Although these paths may be individually editable, their decomposition can make it difficult to identify corresponding semantic units with the required granularity. Such cases contribute to \emph{Unresolved object matching}, while the absence of an identifiable native counterpart is recorded separately as \emph{No matched native object}. These labels reflect correspondence and structural evaluation outcomes rather than necessarily indicating that the graphical content is absent.

\paragraph{General-purpose Agent Harnesses.}
We observe cases where agent harnesses merge a rectangle and its internal text into a single PowerPoint shape with editable text. In contrast, the reference represents the rectangle and text as separate objects. Although the merged object remains editable, its constituent structure differs from the reference. During shape evaluation, the matched object inventory may therefore include text content that belongs to a separate reference unit, complicating independent object correspondence. Such cases can contribute to \emph{Unresolved object matching} and related structural validation failures. This illustrates that editability requires not only modifiable content but also appropriate separation of independently editable components.

\paragraph{Pixel2Primitives.}
Pixel2Primitives substantially reduces these structural failures. Its remaining losses primarily arise from graphical elements represented as raster images instead of native geometry (\emph{Rasterized geometry}) and text that is fragmented or lacks the required native structure (\emph{Fragmented/non-native text}). Additional deductions from \emph{Unsupported evaluator operation} reflect limitations of the editing adapter rather than verified reconstruction defects.

}

\AppendixSection{app:human_agreement}{Agreement with Human Expert Judgments}

\AppendixContent{
We examine whether automatic Fidelity and Editability scores agree with human judgments of reconstructed scientific figures. The analyses use four experts' Fidelity ratings and a separate set of four experts' Editability ratings on the same 180 reconstructions of 30 reference figures.
}

\AppendixSubsection{app:human_instance_agreement}{Instance-level Fidelity Agreement}
\AppendixContent{
\begin{figure*}[tp]
    \centering
    \includegraphics[width=\textwidth]{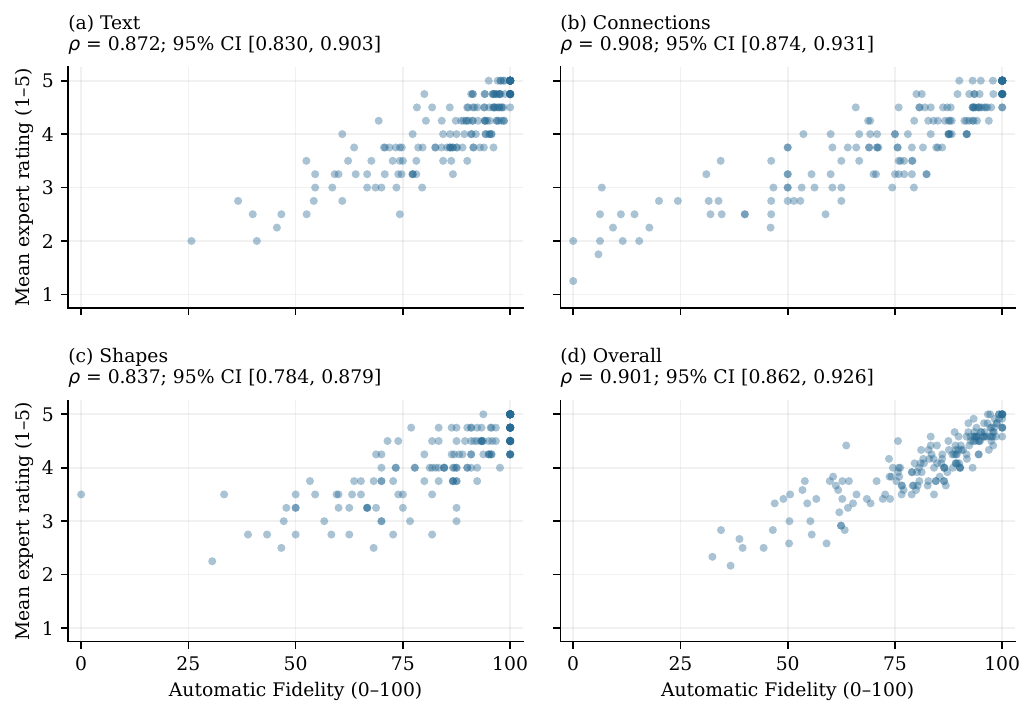}
    \caption{Agreement between automatic Fidelity and the mean ratings of four experts on 180 reconstructions of 30 reference figures. Each point represents one reconstruction; overlapping points are shown without jitter. Overall averages text, connections, and shapes within each reconstruction. Spearman correlations are computed on the retained trials; 95\% confidence intervals use 5,000 bootstrap resamples of reference figures, stratified by difficulty, with each figure's retained reconstructions and all four experts' ratings sampled together.}
    \label{fig:human_fidelity_agreement}
\end{figure*}

\begin{table*}[b]
\centering
\caption{Fidelity ratings averaged over four experts on the same 30 reference figures (six reconstructions per figure). Human scores use a 1--5 scale; automatic scores use a 0--100 scale. Overall is the equal-weight mean of text, connections, and shapes. All scores correspond to the frozen predictions used in this study.}
\label{tab:human_fidelity_means}
\footnotesize
\setlength{\tabcolsep}{4pt}
\renewcommand{\arraystretch}{1.1}
\begin{tabular*}{\textwidth}{@{\extracolsep{\fill}}llrrrrr@{}}
\toprule
Method / Harness & Backbone & \multicolumn{4}{c}{Human Fidelity (1--5)} & Automatic \\
\cmidrule(lr){3-6}
 & & Text & Conn. & Shapes & Overall & Overall \\
\midrule
DrawAI & GPT-5.6 Sol & 3.88 & 3.55 & 4.10 & 3.84 & 77.38 \\
DrawAI & GLM-5.3 Flash & 3.44 & 2.95 & 3.83 & 3.41 & 60.77 \\
AutoFigure-Edit & GPT-5.6 Sol & 4.35 & 4.11 & 4.09 & 4.18 & 87.99 \\
ZCode & GLM-5.3 Flash & 4.06 & 3.94 & 4.12 & 4.04 & 82.23 \\
Claude Code & Claude Opus 5 & 4.39 & 4.39 & 4.34 & 4.37 & 90.41 \\
Pixel2Primitives & GLM-5.3 Flash & 4.54 & 4.60 & 4.61 & 4.58 & 93.49 \\
\bottomrule
\end{tabular*}
\end{table*}

\paragraph{Study Design.}
We randomly sample 10 reference figures without replacement from each difficulty level, yielding 30 figures. Sampling is restricted to the 150 figures with available outputs from all six evaluated method--backbone configurations and does not use automatic scores. These configurations comprise DrawAI with GPT-5.6 Sol and GLM-5.3 Flash, AutoFigure-Edit with GPT-5.6 Sol, ZCode with GLM-5.3 Flash, Claude Code with Claude Opus 5, and Pixel2Primitives with GLM-5.3 Flash. All predictions are frozen before human evaluation.

Each trial displays a reference figure alongside one reconstructed figure. Method identities and automatic scores are hidden, and the 180 trials are presented in a fixed randomized order, with outputs from the same reference never appearing consecutively. Four experts independently rate each reconstruction from 1 to 5 for text, connections, and shapes, yielding 2,160 category ratings. Scores range from severe discrepancies (1) to high agreement without obvious errors (5). Text ratings assess content, readability, and layout; connection ratings assess endpoints, direction, branches, and paths; shape ratings assess appearance, placement, and completeness. These image-based judgments evaluate Fidelity only.

\paragraph{Agreement Analysis.}
For reference figure $i$, reconstruction configuration $m$, and category $c$, let $h^{(r)}_{imc}\in\{1,\ldots,5\}$ denote expert $r$'s rating. We average the four ratings as $h_{imc}=\frac{1}{4}\sum_{r=1}^{4}h^{(r)}_{imc}$ and compare the result with the automatic Fidelity score $a_{imc}\in[0,100]$. Spearman rank correlation is computed across these retained reconstructions for each category. Overall scores are obtained by equally averaging the three categories:
\begin{equation}
    \bar h_{im}=\frac{1}{3}\sum_c h_{imc},
    \qquad
    \bar a_{im}=\frac{1}{3}\sum_c a_{imc}.
\end{equation}
We compute Overall correlation across all 180 reconstructions, assigning average ranks to ties. We estimate 95\% percentile confidence intervals using 5,000 bootstrap resamples of reference figures, stratified by difficulty. Each sampled figure retains all six reconstructions and all four experts' ratings, preserving within-figure dependencies. These intervals quantify sampling uncertainty conditional on the four participating experts.

\paragraph{Results.}

Figure~\ref{fig:human_fidelity_agreement} shows positive correlations across the 180 evaluated reconstructions, with Spearman's $\rho$ of 0.872 for text, 0.908 for connections, and 0.837 for shapes. Overall correlation reaches $\rho=0.901$ (95\% CI: 0.862--0.926). Table~\ref{tab:human_fidelity_means} reports method-level human and automatic scores. Their Overall scores yield identical rankings of the six configurations, with Pixel2Primitives (GLM-5.3 Flash) achieving the highest mean human score of 4.58/5.

\newpage
\paragraph{Scope and Limitations.}
Pairwise Spearman correlations between experts' Overall ratings across all 180 reconstructions range from 0.444 to 0.558, indicating variability in individual judgments. This Fidelity analysis validates rank-level alignment but does not establish exact agreement on individual evaluation decisions. The reported confidence intervals reflect reference-figure sampling rather than uncertainty over a broader population of raters.

}

\AppendixContent{\clearpage}
\AppendixSubsection{app:human_editability_agreement}{Instance-level Editability Agreement}
\AppendixContent{
\begin{figure*}[tp]
    \centering
    \includegraphics[width=\textwidth]{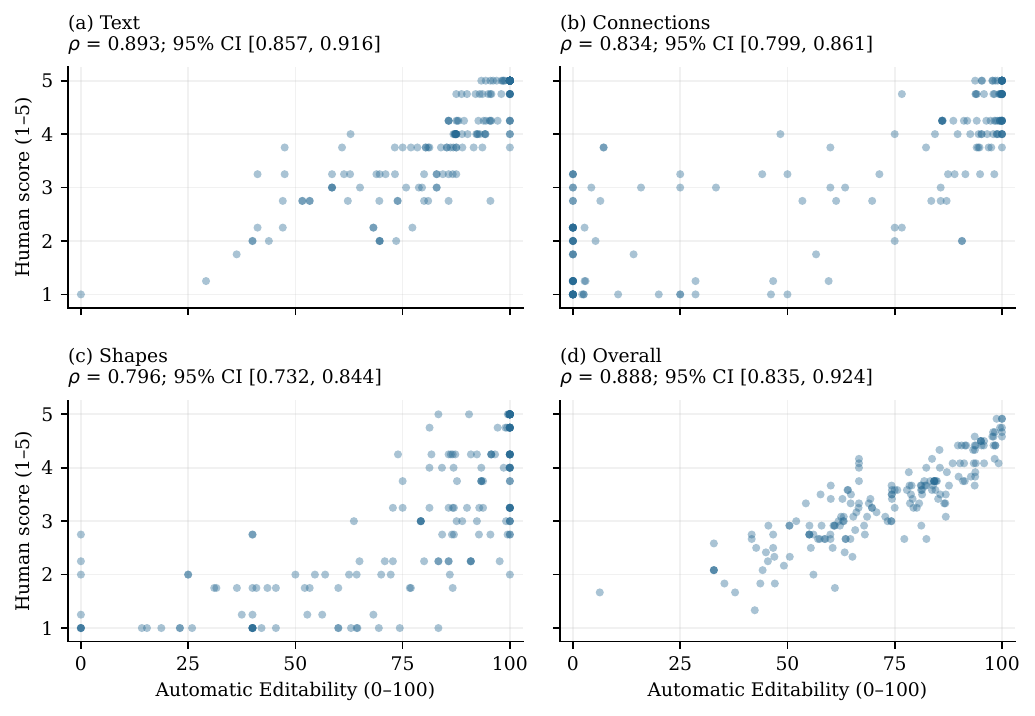}
    \caption{Agreement between automatic Editability and the mean ratings of four experts on 180 reconstructions of 30 reference figures. Each point represents one reconstruction; overlapping points are shown without jitter. Overall averages text, connections, and shapes within each reconstruction and requires all three automatic scores. Spearman correlations are computed across all 180 reconstructions; 95\% confidence intervals use 5,000 bootstrap resamples of reference figures, stratified by difficulty, retaining all six reconstructions and all four experts' ratings for each sampled figure together.}
    \label{fig:human_editability_agreement}
\end{figure*}

\paragraph{Ratings and Matching.}
Four experts provide separate Editability ratings on a 1--5 scale for text, connections, and shapes for each of the same 180 reconstructions, yielding 2,160 category ratings. We align these ratings with automatic Editability scores by trial identifier and verify the reference figure, reconstruction configuration, and difficulty metadata.

\paragraph{Agreement Analysis.}

For each reconstruction and category, we average the four experts' ratings and compare this mean with the corresponding automatic category score on a 0--100 scale. Overall is the equal-weight mean of text, connections, and shapes for each reconstruction, providing a per-reconstruction summary before aggregation across cases and difficulty levels. We require all three automatic category scores for Overall. Spearman correlations use average ranks for ties. To preserve exact ties, human Overall scores are computed by summing the twelve integer ratings before division by twelve. We estimate 95\% percentile confidence intervals with 5,000 reference-figure bootstrap resamples, stratified by difficulty, retaining all six reconstructions and all four experts' ratings for each sampled figure together. Correlations are computed across all 180 reconstructions for each category and Overall.

\begin{table*}[t]
    \centering
    \caption{Comparison of human and automatic Editability scores. Human ratings are averaged across four experts on a 1--5 scale, while automatic scores are reported on a 0--100 scale. Overall scores are equally averaged across text, connections, and shapes.}
    \label{tab:human_editability_means}
    \footnotesize
    \setlength{\tabcolsep}{4pt}
    \renewcommand{\arraystretch}{1.1}
    \begin{tabular*}{\textwidth}{@{}l@{\extracolsep{\fill}}lrrrrr@{}}
        \toprule
        \textbf{Method / Harness} & \textbf{Backbone}
        & \multicolumn{4}{c}{\textbf{Human Editability (1--5)}}
        & \multicolumn{1}{c}{\textbf{Automatic (0--100)}} \\
        \cmidrule(lr){3-6} \cmidrule(l){7-7}
        & & Text & Conn. & Shapes & Overall & Overall \\
        \midrule
        DrawAI & GPT-5.6 Sol
        & 3.39 & 1.72 & 2.81 & 2.64 & 53.90 \\
        DrawAI & GLM-5.3 Flash
        & 3.23 & 2.02 & 3.18 & 2.81 & 53.53 \\
        AutoFigure-Edit & GPT-5.6 Sol
        & 4.11 & 3.77 & 3.37 & 3.75 & 82.56 \\
        ZCode & GLM-5.3 Flash
        & 4.43 & 3.87 & 2.27 & 3.52 & 78.41 \\
        Claude Code & Claude Opus 5
        & 4.22 & 3.53 & 2.59 & 3.45 & 77.78 \\
        Pixel2Primitives & GLM-5.3 Flash
        & 4.38 & 4.26 & 4.02
        & 4.22 & 93.04 \\
        \bottomrule
    \end{tabular*}
\end{table*}

\newpage
\paragraph{Results.}
Figure~\ref{fig:human_editability_agreement} shows positive rank correlations between automatic Editability and mean expert ratings: $\rho=0.893$ for text, $0.834$ for connections, and $0.796$ for shapes. Overall reaches $\rho=0.888$ (95\% CI: 0.835--0.924). Table~\ref{tab:human_editability_means} reports method-level means using the same complete reconstructions for human and automatic scores within each configuration. The human and automatic rankings by mean Overall Editability differ only in the relative order of the two DrawAI configurations. Pixel2Primitives with GLM-5.3 Flash ranks first on this subset in both evaluations (4.22/5 for human ratings and 93.04/100 for automatic scores).

\newpage
\paragraph{Scope and Limitations.}
These results measure rank-level alignment with the supplied Editability judgments, rather than exact agreement on individual editing operations. The rating exports do not document which editing actions the experts performed, so this analysis does not establish operation-by-operation human validation. Confidence intervals quantify reference-figure sampling uncertainty conditional on the participating experts.
}